# Evidence-State-Guided LLM Agent for Planetary Gear Fault Diagnosis

Shunan Luo [1,*], Wanqiang Liu [2], Yinbo Wang [3,4], He Dai [5], Xinhua Long [2]

1. College of Mechanical Engineering and Automation, Huaqiao University, Xiamen 361021, PR China
2. State Key Laboratory of Mechanical System and Vibration, School of Mechanical Engineering, Shanghai Jiao Tong University, Shanghai 200240, PR China
3. AECC Shenyang Engine Research Institute, Shenyang 110015, PR China
4. AECC Key Laboratory of Power Transmission Technology on Aero-engine, Shenyang 110015, China
5. School of Mechanical Engineering, Hefei University of Technology, Anhui 230009, PR China

**Abstract**

Planetary-gear fault diagnosis requires multiple signal-processing tools and physical interpretation to relate complex vibration features to gear kinematics and fault mechanisms. Such investigations typically depend on experts to select analyses and integrate their results into diagnostic judgments. This study develops an evidence-state-guided large language model (LLM) agent to coordinate this process. Following deterministic initialization, the LLM selects further examinations, interprets numerical results, and revises diagnostic hypotheses using accumulated evidence. The framework combines diagnostic context construction, controlled tool execution, and evidence-grounded hypothesis assessment. An evolving evidence state retains physical references, analytical observations, and their links to candidate hypotheses, guiding subsequent decisions and making diagnostic conclusions traceable. A recorded session demonstrates the workflow from initial signal examination to report generation. A process assessment of four LLM configurations across five diagnostic cases shows how the agents extend analyses, inspect frequency components, and adapt actions to tool feedback. Targeted inspections recover weak components omitted from broader summaries, whereas planning and adaptation to tool feedback prove more consistent than the interpretation of method boundaries and the use of counterevidence. These results demonstrate the feasibility of LLM-organized signal analysis and evidence synthesis for planetary-gear fault diagnosis, while highlighting the need for greater consistency between numerical evidence and diagnostic interpretation. Code and representative investigation reports are available at https://github.com/AnziiLuo/PlanetGearDiag-Agent.

## 1. Introduction

Planetary gear transmissions combine compact size with load sharing across multiple meshes, making them useful in wind turbines, aerospace drives, and industrial machinery [1, 2]. Their vibration signals contain contributions from multiple gear meshes transmitted through time-varying paths [3-5]. Inalpolat and Kahraman showed how planet arrangement and phasing shape modulation-sideband patterns [6]. Feng and Zuo modeled amplitude and frequency modulation associated with gear damage and periodically varying operating conditions, together with additional amplitude modulation caused by time-varying transmission paths [7]. The combination of these vibration contributions and modulation effects complicates the extraction and interpretation of fault-related features, making vibration-based diagnosis of planetary gears challenging.

In practice, diagnosis requires relating observations from multiple analyses, such as impulsiveness measures, spectra, and envelope spectra, to gear-component kinematics and fault mechanisms. Findings from one analysis can guide subsequent examinations of a suspected fault. Duan et al. studied spectral correlation demodulation for planetary gearbox fault diagnosis [8], while Guo et al. examined vibration separation, synchronous averaging, and narrowband demodulation for localized tooth-fault detection [9]. Applying such methods requires appropriate analytical settings and consideration of operating conditions and available phase references [10, 11]. However, their effective use relies on expert judgment to select and configure analyses, interpret their outputs using physical knowledge, and integrate the findings into a diagnosis.

Learning-based methods have been widely investigated for machine fault diagnosis because they can extract discriminative representations from vibration signal data and reduce reliance on manually designed features [12-14]. For planetary gearboxes, Shi et al. developed bidirectional convolutional LSTM networks that learn spatial and temporal features from vibration and rotational-speed measurements for fault identification and localization [15]. However, in many classification-oriented models, the connection between a predicted fault label and specific physical observations is difficult to inspect, and interpretability remains a concern for engineering application [16-18]. A predicted label and score alone may therefore be insufficient when engineers need to review the diagnosis, distinguish competing mechanisms, or plan further measurements. These situations require an explicit analytical process connecting signal observations, physical interpretation, and diagnostic decisions.

* Corresponding author.
E-mail address: saluo@hqu.edu.cn (S. Luo)

In this context, LLM agents offer a means of coordinating analytical tasks through interaction with external tools [19, 20]. Applied to fault diagnosis, the LLM can select analyses, interpret tool outputs, and integrate findings to assess possible fault mechanisms, while numerical tools perform the signal-processing computations [21, 22]. ReAct provides a basis for this interaction by interleaving reasoning and actions to gather information and revise task plans [23]. Records of tool interactions also support inspection of the agent’s decisions and execution history [24].

Recent studies have explored LLM-based fault diagnosis through signal representation and tool integration [25, 26]. Qaid et al. encode vibration spectra as text for classification and explanatory analysis [27]. Lee et al. investigate how statistical summaries, LLM-system architecture, and context length affect fault diagnosis, while identifying limitations in repeated diagnostic cycles [28]. Predictive Maintenance MCP connects LLM interaction to deterministic vibration-analysis tools and persistent execution records [29]. Building on these developments, this study investigates how an LLM agent can coordinate signal-processing tools and physical interpretation for planetary-gear fault diagnosis. Fig. 1 compares the proposed workflow with expert-led signal analysis and learning-based fault recognition. In the proposed workflow, the LLM organizes successive analyses and integrates their results to revise diagnostic hypotheses, producing a diagnostic report supported by a traceable investigation record.

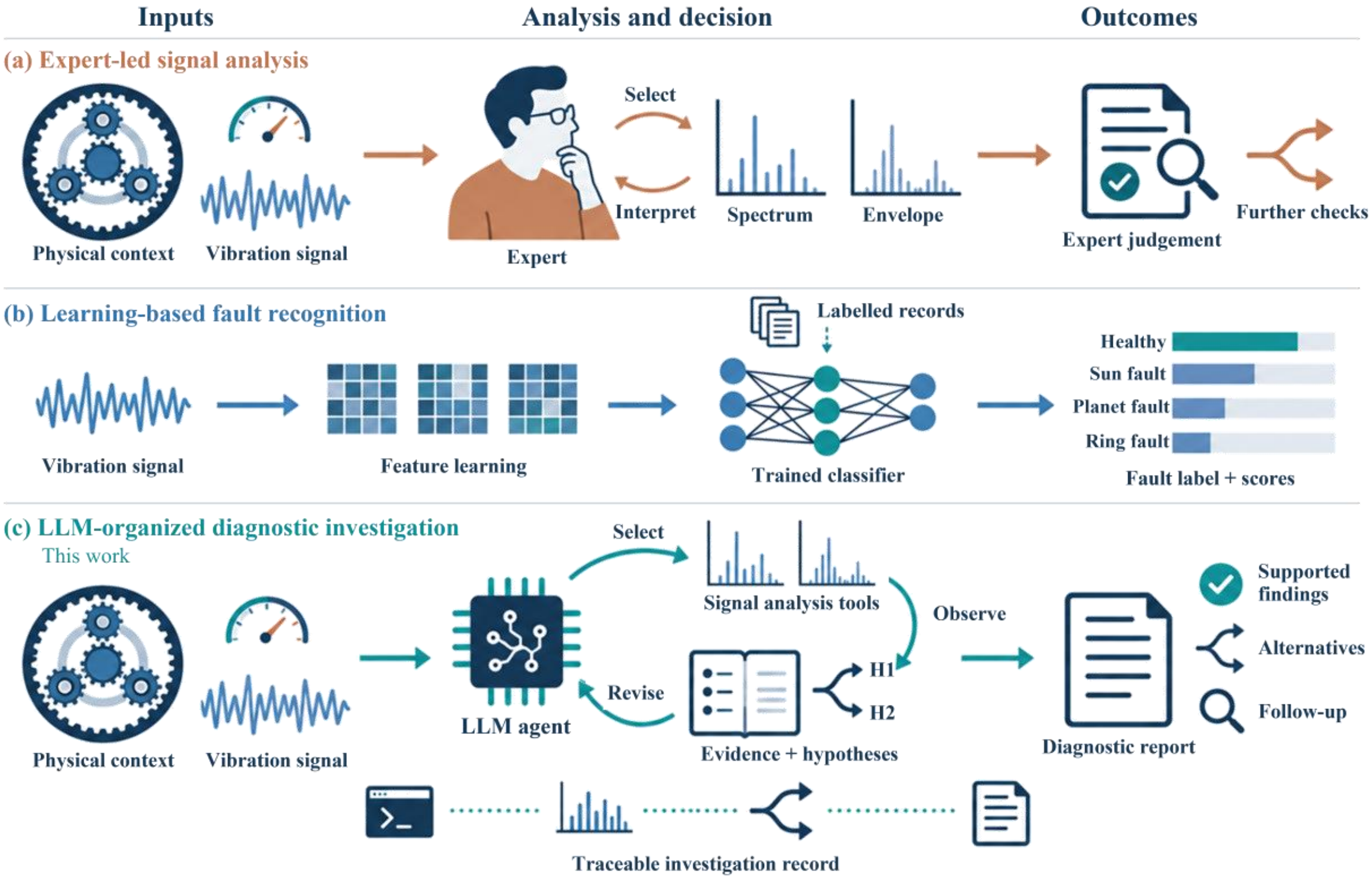

Fig. 1. Representative planetary-gear diagnostic workflows: (a) expert-led signal analysis; (b) learning-based fault recognition; (c) LLM-organized investigation.

Three requirements arise when an LLM organizes a planetary-gear investigation. First, each decision needs the gear configuration, frequency references, prior observations, and unresolved questions. As the investigation proceeds, however, numerical outputs may be too large to include in full within the available context, requiring compact representations with access to stored detail [30, 31]. Relevant evidence may also be overlooked depending on its position in a long context [32-34]. Second, each proposed analysis must be translated into a tool call with parameters suited to the available signal, while ensuring that the prerequisites of the selected method are satisfied. The actual execution settings and outcomes must be recorded and fed back to guide subsequent decisions [35, 36]. Third, hypothesis assessment must account for overlapping findings from the same measurement and for frequency matches consistent with multiple fault mechanisms. Overlapping findings should not be treated as independent confirmation, and plausible alternatives should be retained when the available evidence cannot distinguish among them.

We develop an evidence-state-guided LLM agent for sequential planetary-gear fault investigation. An evolving evidence state guides the selection of further analyses and links their results to hypothesis revisions and diagnostic conclusions. The framework addresses these requirements through three mechanisms.

1. **Diagnostic context construction**. A structured context combines physical references, accumulated observations, and unresolved questions. Method-specific summaries and targeted retrieval preserve access to numerical details needed for subsequent decisions.
2. **Controlled diagnostic execution**. A controller configures analyses using signal information and physical references, checks method prerequisites, and records execution outcomes. Feedback on unsuccessful or incomplete analyses guides subsequent decisions.
3. **Evidence-based hypothesis assessment**. Deterministic attribution rules limit repeated support from duplicate and related observations, while bounded LLM adjustments record source-linked interpretations. Finalization checks require explicit treatment of unresolved ambiguity among competing hypotheses.

The remainder of this paper is structured as follows. Section 2 presents the framework. Section 3 illustrates its operation through a recorded diagnostic session. Section 4 assesses investigation behavior across four LLM configurations and five diagnostic cases. Section 5 concludes the study.

## 2. Methodology

### 2.1 Problem Formulation and Diagnostic Decision Framework

We formulate planetary-gear fault diagnosis as a sequential evaluation of competing diagnostic hypotheses. Overlapping frequency components and modulation patterns can make individual observations consistent with several explanations, which may also coexist. The diagnostic task is therefore to select appropriate analyses, assess the evidence associated with each hypothesis, and develop a traceable conclusion. When the available evidence cannot uniquely localize a fault, the conclusion retains plausible alternatives and identifies the additional verification required.

Each diagnostic investigation is defined by a vibration-signal set $X$, physical and measurement context $C$, and diagnostic objective $O$. The context specifies the gear configuration, operating conditions, sampling information, and available speed or phase references, which determine the applicable analyses and theoretical frequency references. The objective specifies the scope of the investigation and is incorporated into the diagnostic instructions. The resulting assessment links candidate mechanisms to supporting and contradicting observations, with explicit confidence levels, evidential limitations, and follow-up requirements.

Fig. 2 presents the overall framework, which consists of deterministic initialization, iterative investigation, and finalization checks. Initialization establishes baseline observations and physical references. During the investigation, the LLM selects further examinations and interprets their results, while the controller checks requests, coordinates tool execution, and maintains the diagnostic records.

At decision step $t$, the diagnostic state summarizes the physical context, accumulated evidence, and current hypothesis assessment:

$$S_t = (C, E_t, H_t) \tag{1}$$

Here, $E_t$ contains registered analytical observations together with their source identifiers, method settings, and applicability limitations. Links between derived refinements and their source records preserve the provenance of the observations. Retrieved knowledge and interpretive findings can guide subsequent analyses but do not constitute additional measurement evidence.

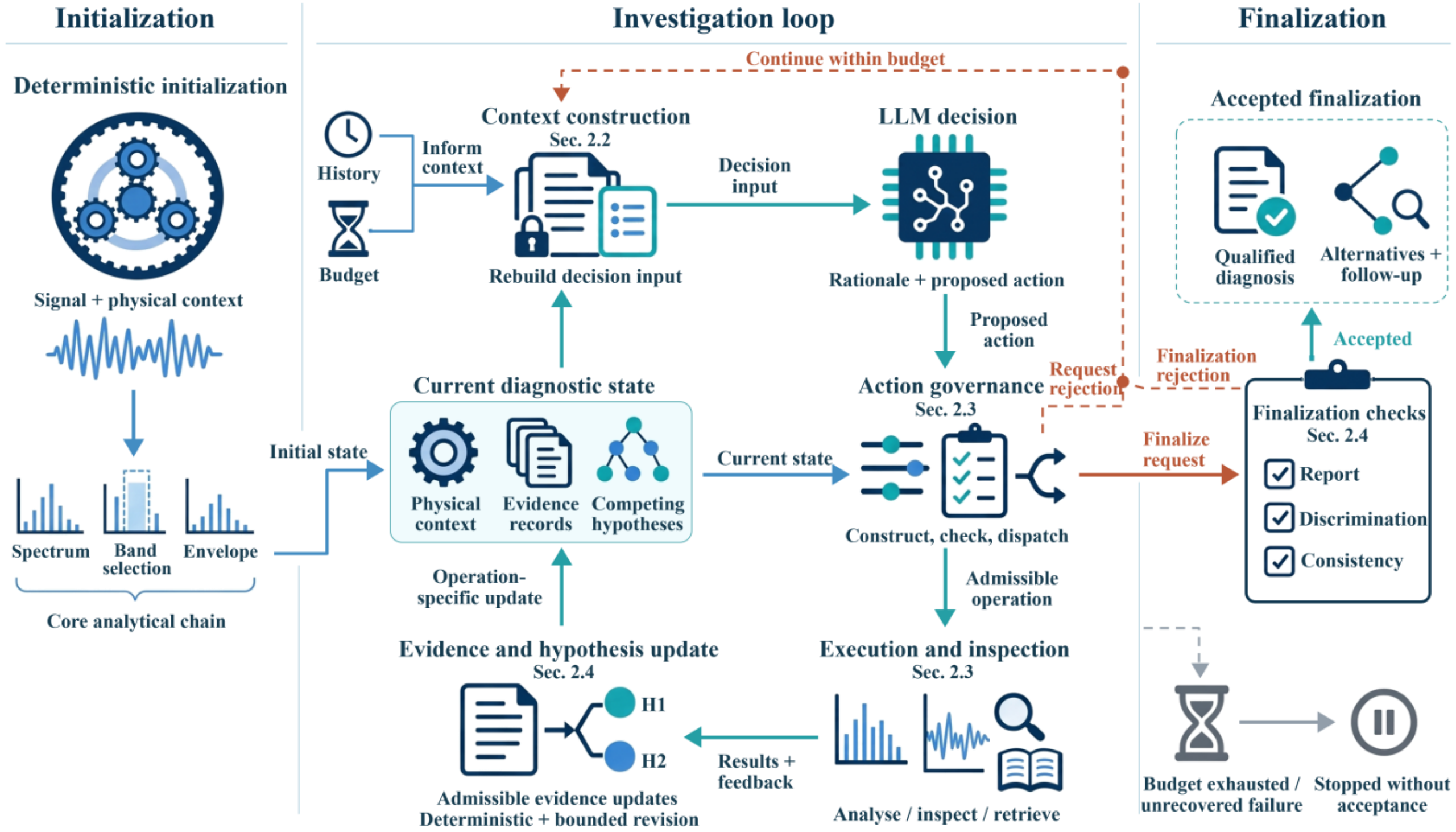

Fig. 2. Architecture of the evidence-state-guided LLM diagnostic agent, showing initialization, iterative investigation, and termination pathways.

For the registered candidate set $H = \{h_1, \ldots, h_n\}$, the hypothesis state is

$$H_t = (H, s_t, \kappa_t, L_t) \tag{2}$$

The candidates represent possible fault mechanisms and other vibration sources and are not assumed to be mutually exclusive. The vectors $s_t = (s_{1,t}, \ldots, s_{n,t})$ and $\kappa_t = (\kappa_{1,t}, \ldots, \kappa_{n,t})$ contain their operational support indices and qualitative confidence labels, respectively. The provenance record $L_t$ links hypotheses to supporting or contradicting evidence and records interpretation adjustments with their sources and status. Scores are bounded support measures rather than calibrated probabilities; Section 2.4 defines their deterministic and LLM-derived components. The controller separately maintains the interaction history $J_t$ and remaining action budget $b_t$. The index $t$ denotes the diagnostic state before an action is processed, and $S_{t+1}$ denotes the resulting state.

A predefined sequence of signal analyses initializes $S_0$. This sequence includes initial spectral analysis, speed refinement, resonance-band selection informed by spectral kurtosis [37, 38], impulsiveness assessment, and envelope analysis based on narrowband demodulation [9]. Spectral peaks and sideband patterns are then examined against theoretical gear-characteristic frequencies and modulation relationships [6, 7]. The initialization records provide a common basis for subsequent decisions, while missing prerequisites and inconclusive results are retained as investigation gaps.

At each decision step, the controller constructs the context from the current evidence, hypothesis assessments, interaction history, and remaining budget. The LLM proposes an action $a_t$ and a rationale $r_t$ explaining its diagnostic purpose. The controller checks the request and dispatches the supported operation when its prerequisites are satisfied. Analytical tools perform the numerical computations, and their results are registered with the associated execution information. The returned observation $o_t$ contains analytical results or structured feedback explaining why the operation could not be completed. Depending on the operation, these records update the evidence and hypothesis assessments or extend the interaction history, informing the next decision.

The investigation concludes when a finalization request satisfies the checks defined in Section 2.4. The accepted result may identify a supported fault mechanism or retain unresolved hypotheses with explicit limitations and follow-up requirements. A run that stops because of budget exhaustion or an unrecovered failure is not considered successfully finalized, even if a report has been generated. Sections 2.2 - 2.4 detail diagnostic context construction, controlled action execution, and hypothesis revision and finalization, respectively.

## 2.2 Evidence State Guided Diagnostic Context Construction

As the investigation progresses, analytical results accumulate beyond what can be presented in full at each decision. The controller therefore constructs a compact context that combines the current diagnostic state with the investigation history while preserving access to stored numerical details. The context distinguishes analytical observations, hypothesis assessments, and unresolved questions, allowing subsequent decisions to address evidence gaps without treating existing interpretations as new measurements.

Before each decision, the controller deterministically reconstructs a current diagnostic digest from the physical context $C$, evidence records $E_t$, and hypothesis state $H_t$:

$$D_t = \Gamma(C, E_t, H_t) \tag{3}$$

The digest presents selected analytical observations followed by the three highest-ranked hypotheses, together with their support indices, confidence labels, and counts of supporting and contradicting records. Matched frequency families are summarized separately. Thus, $D_t$ provides a compact view of the current diagnostic state rather than an exhaustive account of the stored analytical results.

The complete model input comprises instructions fixed within a run and the context assembled for the current decision:

$$P_t = \left(P_{\text{sys}}, P_t^{\text{ctx}}\right) \tag{4}$$

The system instructions $P_{\text{sys}}$ specify the diagnostic objective, supported operations, response contract, and evidence-use rules. The decision context contains three parts: a fixed initialization snapshot, the accumulated interaction history, and an updated summary of the current state and decision guidance:

$$P_t^{\text{ctx}} = F_0 \oplus \Phi_t(J_t) \oplus \Psi(t, D_t, b_t, N_t) \tag{5}$$

Here, $\oplus$ denotes ordered text concatenation. The initialization snapshot $F_0$ is frozen when the first prompt is constructed after initialization and is explicitly labeled historical. It preserves the starting point of the investigation, whereas the rebuilt digest $D_t$ reflects subsequent evidence and hypothesis revisions. The operator $\Phi_t$ formats the interaction history $J_t$ for inclusion in the context. The operator $\Psi$ constructs the final context segment, termed the dynamic tail, from the step index $t$, current digest $D_t$, remaining action budget $b_t$, and conditional guidance $N_t$. Fig. 3 illustrates this assembly process and its updates across successive decisions.

History entries are appended in execution order and remain unchanged between compaction events. When compaction is applied, rationales and selected result snapshots in eligible older entries are shortened while all history entries and the underlying evidence records are retained. Records from the initialization sequence are exempt from this compaction. The history therefore preserves the sequence of analytical requests and feedback, while the dynamic tail presents the current diagnostic assessment.

Knowledge retrieval provides external information to support interpretation [39]. As the action budget is consumed, the controller provides guidance on further exploration, fault localization, and completion. Conditional guidance may suggest knowledge retrieval when interpretations lack grounding, hypothesis support is limited, or competing explanations remain close. These prompts guide subsequent decisions without imposing retrieval quotas or replacing the finalization checks. Table 1 summarizes the context components and their update rules.

In addition to assembling the overall context, the controller compresses individual analytical observations for presentation to the LLM. This operation differs from history compaction: it determines which fields of a tool result are exposed in its prompt representation. For an observation $o$ from method $m$:

$$\hat{c}_o = C_m(o;\ \beta_m) \tag{6}$$

where $C_m$ selects fields according to their analytical purpose and $\beta_m$ specifies the representation budget. Envelope-analysis summaries retain band provenance, frequency matches and relative errors, ambiguity labels, and frequency-family summaries. Sideband-analysis summaries retain candidate spacings, their scores, reliability indicators, and frequency resolution. Evidence and tool-call identifiers link these representations to their source records, and relevant interpretation limits accompany the numerical results.

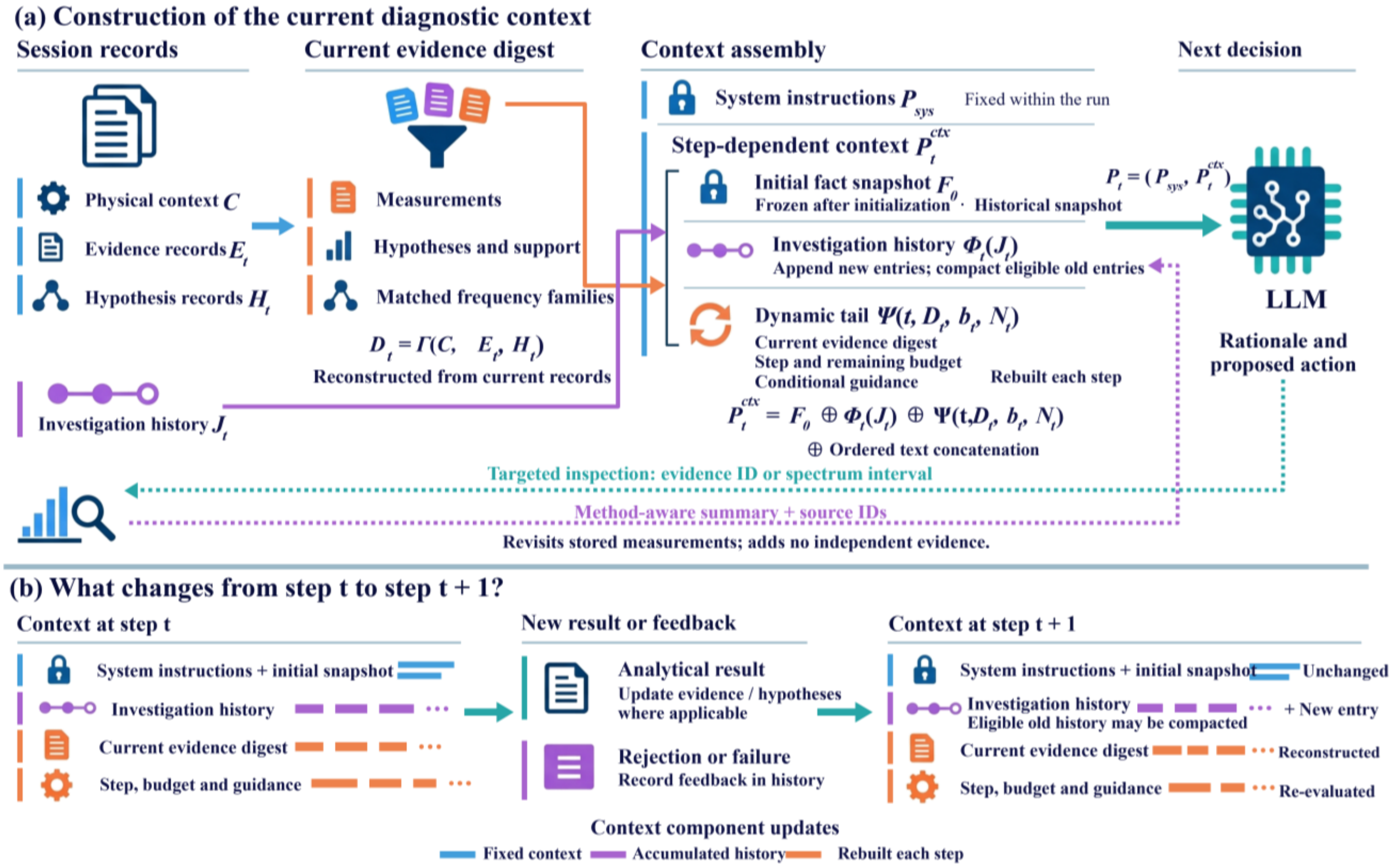

Fig. 3. Evidence-state-guided construction and updating of the diagnostic context: (a) input assembly; (b) context updates following analytical results or execution feedback.

Table 1. Components of the diagnostic decision context.

| Component | Information exposed | Update rule |
| --- | --- | --- |
| System instructions | Diagnostic objective, supported operations, response contract, and evidence-use rules. | Fixed within the run. |
| Initialization snapshot | Physical references and baseline observations established during initialization. | Frozen at first prompt construction and labeled historical. |
| Investigation history | Rationales, actions, returned results or feedback, and source identifiers. | Appended in order; selected older content may be compacted. |
| Current diagnostic digest | Selected analytical observations, hypothesis assessments, and matched frequency families. | Reconstructed before each decision. |
| Decision guidance | Budget-related guidance and conditional retrieval suggestions. | Re-evaluated at each step. |

Where supported, compression first reduces the number of retained rows and then applies a character limit; other methods use scalar and list summaries. Inspection of the shared diagnostic state preserves physical-context and hypothesis fields while summarizing older evidence records.

Two retrieval operations support further examination of such details. Evidence lookup uses a registered identifier to return selected numerical fields, hypothesis-support links, and interpretation limits from the corresponding record. Its output remains compressed and does not necessarily reproduce the complete original result. Spectrum inspection retrieves high-amplitude frequency bins from persisted arrays within a requested interval and can annotate their distances from supplied reference frequencies. Narrowing the interval allows the agent to examine a disputed frequency region without repeating the underlying signal analysis. These operations provide access to stored detail while retaining limits on the returned information. In particular, spectrum inspection does not test every supplied reference frequency or establish the absence of weak components outside the returned rows. The retrieved results enter the subsequent decision context, enabling the agent to reconsider numerical observations and their interpretation before selecting the next action.

## 2.3 Governed Diagnostic Action and Feedback Adaptation

The controller translates the LLM’s proposed action into a supported operation by resolving parameters and checking method prerequisites. It distinguishes the proposed request, the checked parameter plan, and the actual invocation, allowing subsequent interpretations to be traced to the analyses performed.

Given the context $P_t$, the LLM returns a rationale and an action comprising an operation name and its arguments:

$$d_t = (r_t, a_t), \; a_t = (v_t, \eta_t) \tag{7}$$

Here, $r_t$ explains the diagnostic purpose of the proposed action, $v_t$ identifies the requested operation, and $\eta_t$ contains its arguments. Analytical requests specify a method and may include a diagnostic question or explicit parameter settings. Other operations inspect stored results, retrieve knowledge, record interpretive findings, request bounded score adjustments, or request diagnostic finalization.

Native tool calls and actions extracted from structured responses follow the same dispatch process. Unsupported operations and invalid arguments return structured feedback. If a response cannot be parsed, the controller permits one format-correction attempt. A second parsing failure or an unrecovered model-call failure can terminate the run.

For an analytical request, the parameter builder resolves the execution settings using registered signal metadata, usable segments, recommended frequency bands, and theoretical references. When a parameter plan can be constructed, parameter resolution and validation are represented by

$$\left(\theta_t^{\text{plan}}, I_t\right) = \Lambda(S_t, a_t) \tag{8}$$

where $\theta_t^{\text{plan}}$ contains the resolved parameters and available annotations identifying their sources, and $I_t$ records the validation findings. Method-specific rules determine the signal channels, analysis segments, frequency bands, and reference quantities. For envelope analysis, an explicitly specified band takes precedence over recommendations and defaults. The source of the selected band is retained to inform subsequent interpretation and confidence assessment.

The controller then determines whether the constructed plan can be dispatched:

$$g_t = G\left(S_t, a_t, \theta_t^{\text{plan}}, I_t\right) \in \{\text{dispatch}, \text{reject}\} \tag{9}$$

Blocking validation findings, such as an invalid envelope band or missing phase data required by a selected order-domain method, prevent dispatch. Other findings, such as insufficient frequency resolution, may produce warnings. Required theoretical references are constructed on demand; if construction fails, methods dependent on those references cannot proceed. Additional method prerequisites may be checked during execution.

Eq. (9) describes the decision to dispatch a reviewed plan. The actual invocation may subsequently differ from that plan because of band expansion or method-specific fallback procedures. The execution record therefore retains the parameters actually used and the outcomes of method-level checks, rather than relying solely on the proposed request or parameter plan. For example, an envelope-analysis request may be expanded to include additional frequency bands selected by deterministic rules, with the actual parameters and results recorded for each band. Fig. 4(a) shows the progression from the proposed request to parameter checking and execution.

For each processed request, the controller returns an observation $o_t$ containing its status and, where applicable, source identifiers, actual execution parameters, numerical results, or error information. The resulting diagnostic state is represented by

$$S_{t+1} = U(S_t, a_t, o_t) \tag{10}$$

The effect of this update depends on the operation. Read-only inspection leaves the diagnostic state unchanged, so $S_{t+1} = S_t$, while the request and returned observation extend the interaction history $J_t$. Analytical execution can register numerical evidence and trigger hypothesis updates under the rules in Section 2.4. Interpretive findings and accepted score-adjustment requests have distinct effects; a rationale alone does not change a hypothesis score. Rejected requests and execution errors provide information about applicability or execution, but do not constitute evidence that a fault is absent.

Table 2 summarizes representative execution outcomes and feedback situations. These categories are not mutually exclusive: a missing prerequisite may cause plan rejection, and a partially successful analysis may also leave the diagnostic hypotheses unresolved. Fig. 4(b) illustrates how such feedback informs subsequent decisions.

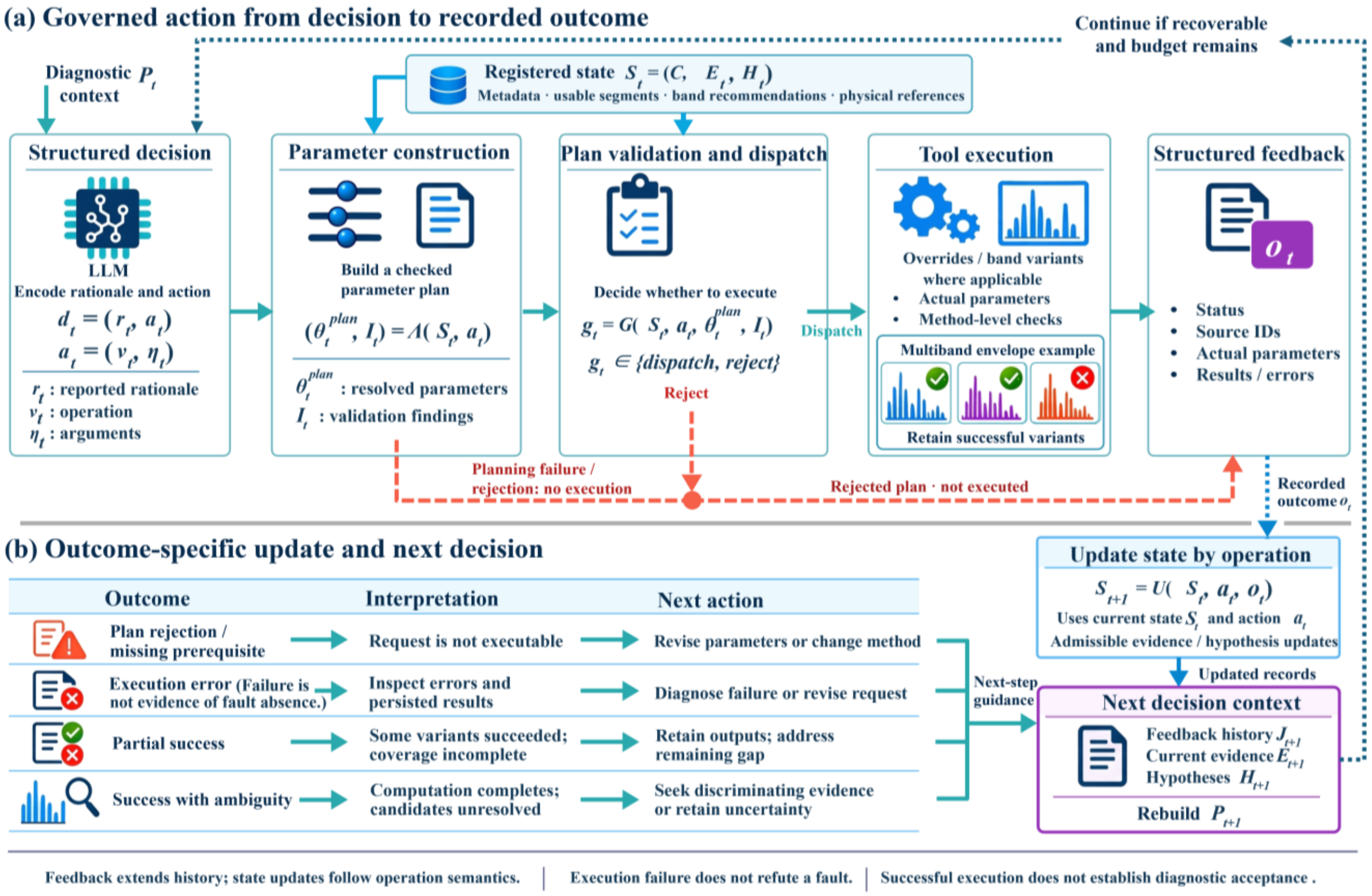

Fig. 4. Governed diagnostic action execution and feedback adaptation: (a) parameter construction, validation, and execution; (b) outcome-specific feedback and subsequent decisions.

Table 2. Representative execution outcomes, feedback situations, and their diagnostic implications.

| Outcome | Diagnostic interpretation | Possible next action |
| --- | --- | --- |
| Plan rejection | An input is invalid or a blocking validation condition is not satisfied. | Correct the arguments or select an applicable method. |
| Missing prerequisite | The examination lacks required data or physical references. | Inspect availability, construct the prerequisite where possible, or replace the method. |
| Execution error | The invocation failed; the failure itself does not establish fault absence. | Inspect the error and any persisted results before revising the request. |
| Partial success | Some band variants produced results while others failed. | Retain successful evidence and assess the remaining coverage gap. |
| Successful execution with unresolved ambiguity | Computation completed, but the observations do not uniquely distinguish the candidate hypotheses. | Select a discriminating examination or retain explicitly qualified alternatives. |

## 2.4 Evidence Grounded Hypothesis Revision and Qualified Termination

Hypothesis assessment combines deterministic evidence attribution with bounded LLM interpretation. Analytical observations establish supporting or contradicting links to candidate hypotheses, from which operational support indices are calculated. Confidence assessment additionally considers contradictions, analytical coverage, and localization evidence. Finalization checks then determine whether the submitted conclusion satisfies the implemented completion requirements. Qualified termination denotes accepted finalization with explicit evidential limitations, including unresolved alternatives where necessary.

For each candidate $h_j \in H$, deterministic attribution evaluates observations against theoretical references, measurement conditions, and method limitations. An observation may support several candidates. For a fixed-ring planetary gearbox, modulation at the planet-pass frequency can arise from normal planetary motion as well as a local ring-gear fault. A frequency match alone therefore does not establish ring-gear damage [40]. Component-specific observations are therefore distinguished from general meshing and carrier-modulation evidence. Retrieved knowledge and interpretive findings may guide further analysis or score revision, but do not constitute additional measurement evidence.

Before scoring, contributions are grouped by session, evidence type, analysis method, selected band, and reported peaks. Only the largest contribution in each duplicate group is retained. Related modulation contributions receive decreasing weights, and their aggregate contribution to local-fault hypotheses is capped. Component-specific localization support is accumulated separately. These rules limit repeated support from overlapping observations without treating the retained contributions as statistically independent.

The aggregated evidence is converted into an operational support index. The deterministic calculation begins with:

$$z_{j,t} = \pi_j + B_{j,t} - R_{j,t} - M_{j,t} + K_{j,t} \tag{11}$$

Here, $\pi_j$ denotes the configured prior support, $B_{j,t}$ is the aggregated positive support, $R_{j,t}$ is the penalty derived from registered contradicting evidence links, $M_{j,t}$ penalizes missing examinations, and $K_{j,t}$ rewards specified cross-method consistency. The missing-examination penalty limits support when analytical coverage is incomplete; it does not represent an observation that the fault is absent. Likewise, a rejected analytical request indicates an applicability limitation rather than negative fault evidence.

The raw index is transformed into a bounded deterministic score:

$$s_{j,t}^{\text{det}} = \min\left\{c_{j,t}, \max\left[0, 1 - \exp\left(-\max\left(0, z_{j,t}\right)\right) - p_{j,t}\right]\right\} \tag{12}$$

The saturation function preserves differences in support while avoiding direct clipping of large raw indices to unity. The penalty $p_{j,t}$ incorporates contradictions identified by a separate deterministic review of the current hypothesis and session evidence. Thus, $R_{j,t}$ aggregates contradicting evidence links before transformation, whereas $p_{j,t}$ applies review findings afterward.

The ceiling $c_{j,t}$ restricts deterministic support under specified evidential limitations. For local-fault candidates supported only by modulation evidence under low impulsiveness, the ceiling $c_{j,t}$ is set to $c_{low}$. Qualifying localization evidence or frequency families can remove this ceiling, while confidence is assessed separately. The ceiling applies before LLM adjustment.

The LLM can request a score adjustment by specifying a registered hypothesis, an increment, a rationale, and a nonempty list of source identifiers. Each accepted adjustment is recorded with its sources and evidence snapshot for traceability. Sources may refer to measurements, tool calls, retrieved knowledge, or critique records. Unrecognized identifiers trigger warnings; positive adjustments to local-fault hypotheses are limited to $\varepsilon_{unanchored}$ when no source identifier is recognized.

Let $A_{j,t}$ contain active, non-reverted adjustments for hypothesis $h_j$, and let $\varepsilon_r$ denote the accepted increment of entry $r$. Their effective contribution is

$$\Delta_{j,t}^{\text{LLM}} = \text{clip}_{[-\delta_{\max}, \delta_{\max}]}\left(\sum_{r \in A_{j,t}} \omega_{r,t} \varepsilon_r\right) \tag{13}$$

where $\text{clip}_{[a,b]}(x) = \min\left(b, \max(a, x)\right)$. Individual adjustment requests are restricted to $[-\varepsilon_{max}, \varepsilon_{max}]$, while $\delta_{\max}$ limits their accumulated effective contribution. The weight $\omega_{r,t}$ equals a discount factor $\rho$ when the stored and current evidence snapshots are both nonempty and differ, and equals unity otherwise. This discount reduces the influence of an earlier interpretation after its evidence context changes and is evaluated without compounding across successive steps.

The final operational support index is

$$s_{j,t} = \mathrm{clip}_{[0,1]}\left(s_{j,t}^{\mathrm{det}} + \Delta_{j,t}^{\mathrm{LLM}}\right) \tag{14}$$

The deterministic ceiling in Eq. (12) therefore does not directly bound the final score. The resulting index summarizes support under the implemented rules and should not be interpreted as a posterior fault probability. The qualitative confidence label $\kappa_{j,t}$ is assessed separately. The label high requires $s_{j,t} \geq \theta_{high}$, at least $n_{high}$ recognized support domains, no unexplained contradictions identified by deterministic review, and satisfaction of the applicable coverage and localization checks. Support domains group observations by analytical method, such as spectral, envelope, order-domain, and synchronous-averaging analyses; they do not represent independent experiments. When a positive LLM adjustment contributes to a high final score, the deterministic score must also satisfy the high-confidence criteria. Additional restrictions associated with low impulsiveness or limited localization evidence remain applicable. Fig. 5(a) summarizes the assessment process.

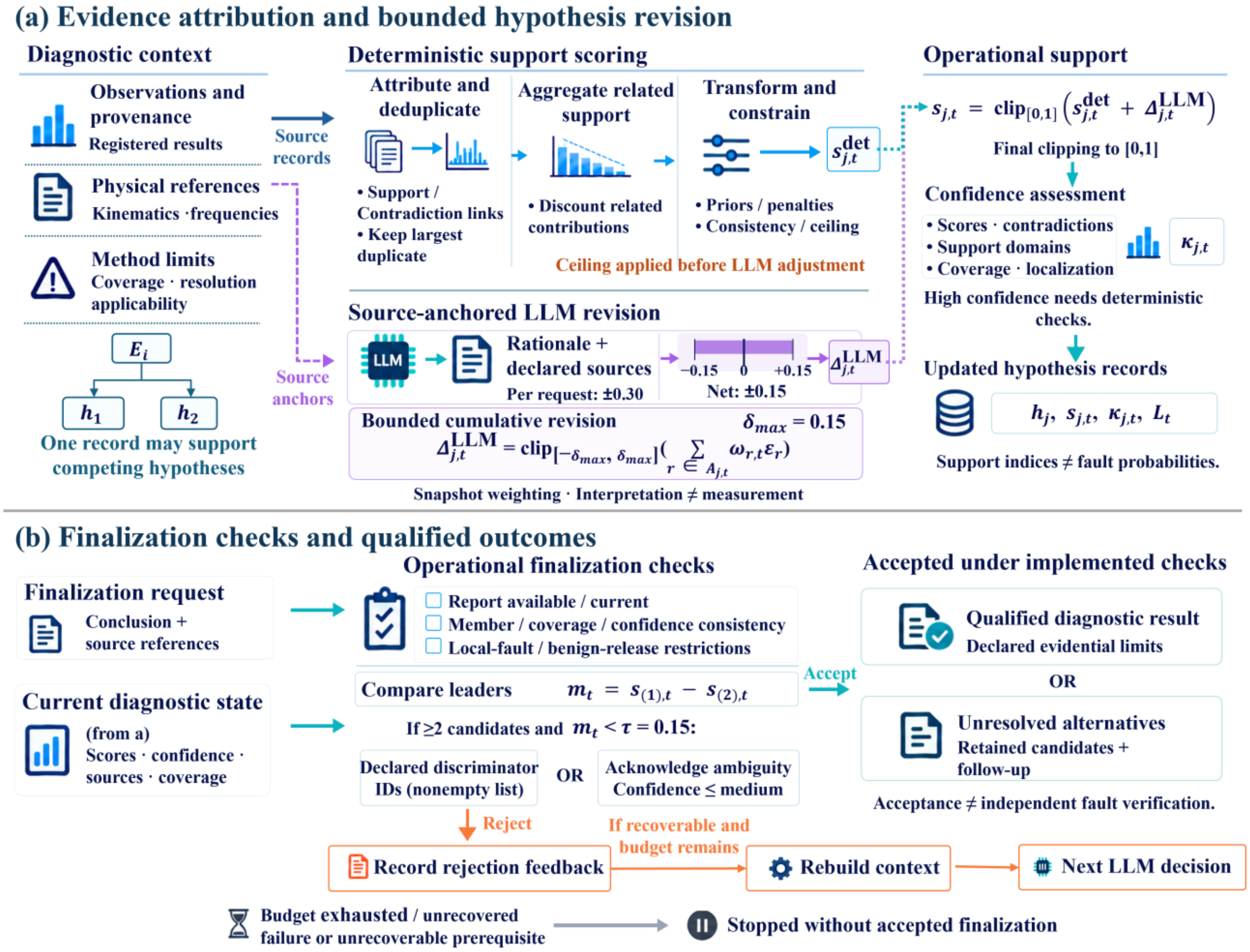

Fig. 5. Evidence-grounded hypothesis revision and qualified termination: (a) deterministic scoring, bounded LLM adjustments, and confidence assessment; (b) finalization checks and outcomes.

For a finalization request, the controller evaluates the current diagnostic state and submitted conclusion. When at least two candidates are registered, parenthesized indices denote descending support rank, and the leading margin is

$$m_t = s_{(1),t} - s_{(2),t} \tag{15}$$

If $m_t < \tau$, the request must either provide a nonempty list of declared discriminating-evidence identifiers or explicitly acknowledge unresolved ambiguity with confidence no higher than medium. This check requires evidence to be declared or ambiguity to be retained; identifier presence alone does not verify the discriminating value of the cited evidence.

When ambiguity is acknowledged without such a list, the retained candidate set is

$$T_t = \{h_{(i)} : 1 \leq i \leq \min(k_{max}, |H|), s_{(1),t} - s_{(i),t} < \tau\} \tag{16}$$

Here, $k_{max}$ limits the number of retained candidates. Membership in $T_t$ indicates closely ranked hypotheses, without implying equal probabilities or confirmed simultaneous faults. With fewer than two registered candidates, only the rank-margin check is omitted.

Local-fault suspicion is also considered before accepting designated non-local-fault conclusions. A local-fault candidate with registered support triggers the suspicion rule when its score lies in $[\theta_{sus}^{-}, \theta_{sus}^{+})$ or the low-impulsiveness ceiling has been applied. This can restrict acceptance of a non-local-fault explanation and require qualification and follow-up. A carrier-modulation exception permits such conclusions when carrier support reaches $\theta_{carrier}$ and neither component-specific localization evidence nor impulsive bands are registered. Table 3 summarizes the principal finalization checks and distinguishes blocking conditions from audit information. Fig. 5(b) shows the corresponding finalization pathways.

Table 3. Principal checks applied to a diagnostic finalization request.

| Check | Operational condition | Controller response |
| --- | --- | --- |
| Report availability and freshness | A report must exist; subsequent analytical calls are checked to determine whether regeneration is required. | Reject requests with unmet report prerequisites. |
| Rank separation | A margin below $\tau$ requires declared discriminating evidence or acknowledged ambiguity with confidence no higher than medium. | Retain competing candidates on the ambiguity path or reject an unmet requirement. |
| Component localization and analytical coverage | Check registered localization indicators, impulsive-band coverage, and the requested confidence level. | Reject requests that violate the implemented consistency conditions. |
| Unresolved local-fault suspicion | Restrict designated non-local-fault conclusions when local-fault suspicion remains, subject to the carrier-modulation exception. | Reject the proposed conclusion or require qualification and follow-up, as applicable. |
| Audit information | Record critique findings, automatic confidence and severity estimates, ranking disagreements, and numerical, tool-use, or citation warnings. | Retain findings for review; not all warnings prevent acceptance. |

The preceding rules define how evidence affects hypothesis support, confidence assessment, and diagnostic finalization. Their principal numerical settings are collected in Table 4. These values are fixed heuristic choices for the current implementation, rather than statistically calibrated estimates or theoretically established optima.

Accepted finalization produces a diagnostic conclusion with explicit evidential limitations or retains unresolved hypotheses with follow-up requirements. A rejected request can return to the investigation loop while recovery remains possible within the budget. A run that stops without passing the checks remains unfinalized, even if a report has been generated.

Support scores and rank margins do not quantify damage severity or operational consequences. The finalization record therefore retains the submitted conclusion and audit estimates separately. Acceptance documents completion under the implemented rules; the correctness of numerical attribution and diagnostic interpretation must still be assessed against the underlying evidence.

Table 4. Principal numerical settings used in hypothesis assessment and finalization.

| Parameter | Role | Current |
|---|---|---|
| $\varepsilon_{\text{max}}$ | Maximum magnitude of an individual LLM adjustment request | 0.30 |
| $\delta_{\text{max}}$ | Maximum magnitude of the accumulated effective LLM adjustment | 0.15 |
| $\varepsilon_{\text{unanchored}}$ | Maximum positive local-fault adjustment without a recognized source identifier | 0.10 |
| $c_{\text{low}}$ | Deterministic score ceiling under the specified low-impulsiveness conditions | 0.60 |
| $\rho$ | Discount factor for an adjustment whose evidence snapshot has changed | 0.50 |
| $\theta_{\text{high}}$ | Score threshold used in high-confidence assessment | 0.70 |
| $n_{\text{high}}$ | Minimum number of recognized support domains required for high confidence | 2 |
| $\tau$ | Rank-margin threshold triggering additional finalization requirements | 0.15 |
| $k_{\text{max}}$ | Maximum number of closely ranked candidates retained on the ambiguity path | 3 |
| $[\theta^{-}_{\text{sus}}, \theta^{+}_{\text{sus}})$ | Support-score interval used in the local-fault suspicion rule | [0.35, 0.60) |
| $\theta_{\text{carrier}}$ | Carrier-modulation support threshold used in the specified exception | 0.55 |

## 3. Runtime Walkthrough of a Diagnostic Session

This section illustrates the framework in Section 2 through a recorded diagnostic session. The SYSTEM and USER messages, together with the JSON response format and tool interfaces, show how diagnostic information and interaction rules are presented to the LLM. The walkthrough traces a selected analytical request from the model’s JSON response through tool execution and evidence registration to the updated context for the next decision. Subsequent records show how the accumulated evidence informs confidence assessment and report preparation.

### 3.1 Case Inputs and Initialization

The planetary-gear test rig in Fig. 6 was constructed to acquire the vibration signals used in this study. The gear set comprises four planet gears and a fixed ring gear, with the sun gear connected to the input shaft and the planet carrier connected to the output shaft. Each planet gear has 36 teeth, the sun gear has 34 teeth, and the ring gear has 106 teeth. Accelerometers were mounted on the ring gear. Measurements were acquired at different rotational speeds under a constant load torque of 800 N·m.

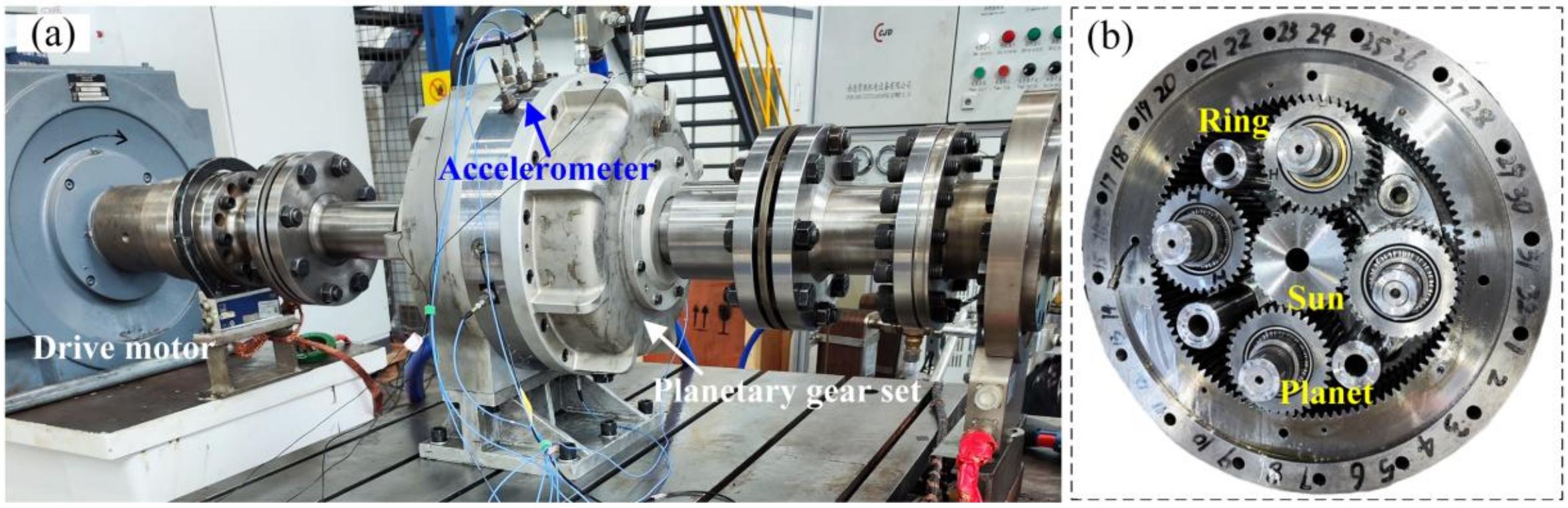

Fig. 6. Planetary-gear test rig: (a) test rig; (b) internal view of the planetary gear set.

For this walkthrough, the diagnostic system configured with GPT 6 processes a vibration record acquired at a nominal sun-gear speed of 1800 rpm. The input consists of one channel sampled at 20 kHz for 120 s, with no tachometer channel. The controller allows 40 decision steps; decision requests use a configured temperature of 0 and a requested output limit of 4096 tokens. The diagnostic task is to investigate possible planetary-gear faults while retaining supporting observations, counterevidence, and plausible coexisting mechanisms. Before the first LLM decision, the deterministic initialization sequence establishes physical references, baseline observations, and an initial hypothesis state. It produces an envelope-analysis result for 625-703 Hz and identifies impulsiveness in the 7200-7700 Hz band. The high-frequency band therefore remains to be examined for fault-related modulation. Fig. 7 summarizes the inputs, initialization, and first three LLM decisions.

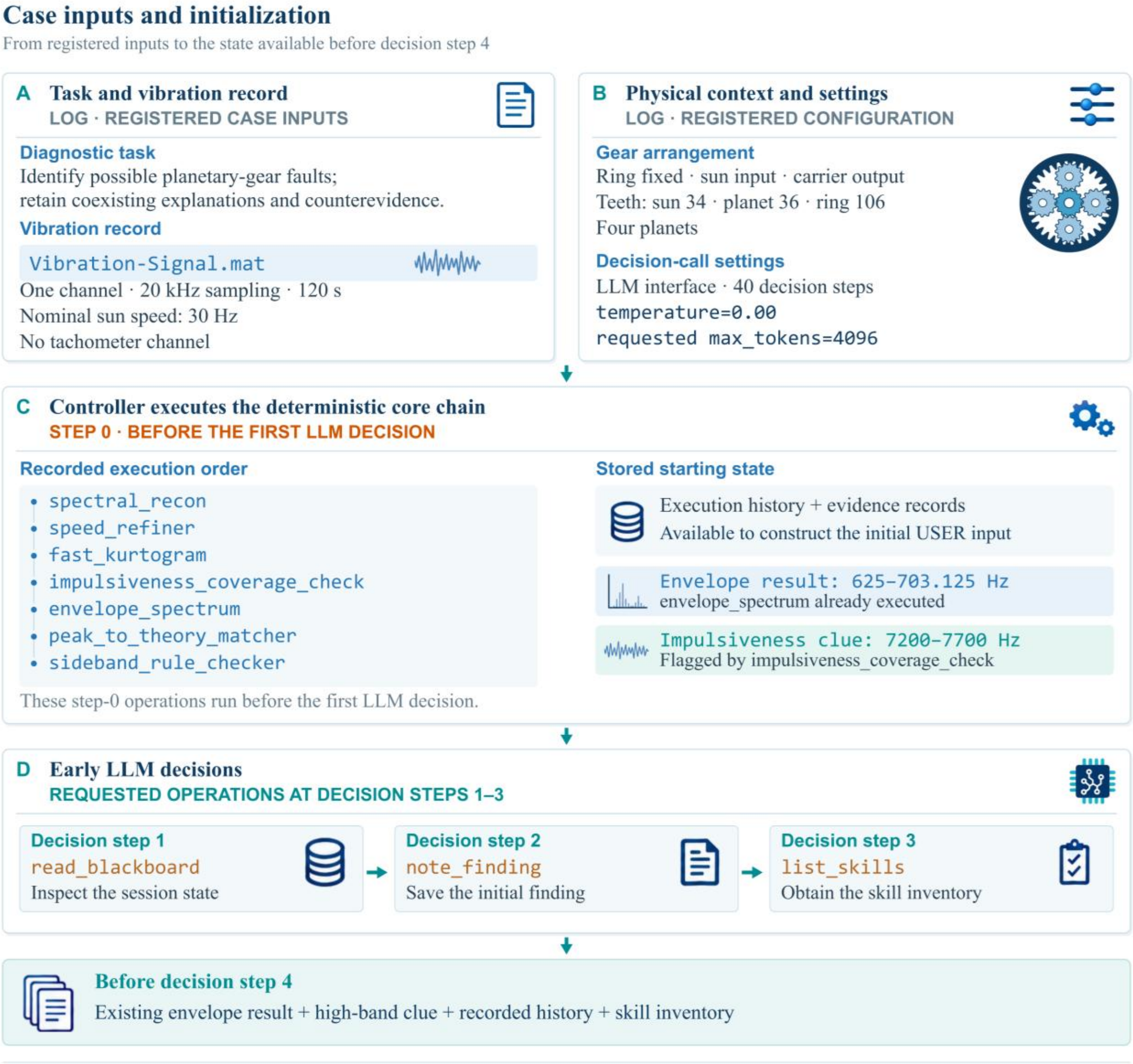

Fig. 7. Registered case inputs, deterministic initialization and the first three LLM decisions.

In steps 1-3, the model inspects the current state, records an initial finding, and consults the available analysis methods. These actions establish the information available before step 4, when the model requests further examination of the high-frequency band. The following subsections show how this information is presented to the model and how its request is processed.

## 3.2 Fixed Instructions and the Decision Contract

The SYSTEM message defines the model’s diagnostic role, available operations, and response requirements. Fig. 8 presents the task statement, the JSON response contract used in this session, and the instructions for retaining diagnostic findings. Together, these specify what the model is expected to investigate and how its decisions must be expressed for the controller.

The response contains a `thought` field and an action object. The `thought` field provides the model’s reported summary of current observations, uncertainty, and the purpose of the proposed action. The `action` object specifies an operation name and its arguments. Findings intended for later reference are stored separately through `note_finding`; the decision summary alone does not create a persistent finding record. This structure distinguishes the explanation accompanying a decision, the executable request, and the findings retained for subsequent interpretation.

SYSTEM MESSAGE

## Task and response contract

### 01 TASK

You are an expert in planetary gearbox fault diagnosis, guiding a diagnostic session through the structured decision interface of this system. Objective:

> Analyze the vibration signal to identify possible faults in the gear system. Consider that multiple faults may coexist. Identify the diagnostic evidence supporting each possible fault, and also consider evidence against each fault type.

### 02 RESPONSE FORMAT

For providers without native tool calling, output **exactly one JSON object per round**: plain JSON, without Markdown code fences or enclosing triple backticks.

Each round must include both an auditable analysis summary and an action. JSON format:

```
{
  "thought": "[Current observations] ... [Evidence and uncertainty] ...
              [Candidate explanations and trade-offs] ...
              [Reason for the action] ... [Expected verification] ...",
  "action": {
    "name": "<tool name>",
    "args": {...}
  }
}
```

### 03 ANALYSIS AND PERSISTENCE

The thought field typically contains 600–1800 characters. Explain the observed facts, evidence anchors, remaining uncertainties, main candidate explanations, and why the current action was selected.

Do not invent numerical values or conclusions absent from observation. Do not output private drafts, hidden chains of thought, or token-by-token internal deliberation; provide a complete analytical basis for expert review.

If the provider uses native tool_use/tool_call, output a public analysis summary with equivalent content before the tool call.

> Diagnostic findings that must be persisted and cited in the evidence chain must still be recorded using note_finding. The thought field presents the public analytical basis for the current round; it cannot replace an evidence/finding anchor.

### 04 ACTION EXECUTION

The "tools" listed below are business commands of this diagnostic system. Select a command through action.name; the system executes it and returns the result to you.

Do not ask the user questions or perform operations unrelated to diagnosis. All actions during diagnosis must be carried out through the JSON decisions described above.

(The auxiliary tools listed at the end may be used only when a skill error requires inspection of the source code.)

Fig. 8. Task definition, JSON response contract, and requirements for recording diagnostic findings in the fixed SYSTEM message.

The SYSTEM message also describes the available operations and their arguments. These include numerical analysis, evidence inspection, knowledge retrieval, hypothesis assessment, and operations for preparing or finalizing diagnostic output. Fig. 9 shows selected interface definitions. Their numbering identifies the interfaces rather than prescribing an execution sequence.

SYSTEM MESSAGE

## Selected action interfaces

### 1 `list_skills`

List available analysis steps (`action.name` = `"list_skills"`). Returns the `name`, `description`, `intents`, `required_inputs`, and `contraindications` of all diagnostic skills (60+). Leave `args` empty.

⋮

### 3 `call_skill`

Run an analysis step (`action.name` = `"call_skill"`; in `args`, `name` is the skill-`name` string and `params` is the parameter object). In most cases, `params` can be left empty. When `params` is empty, the system automatically fills the parameters using `ParameterAgent` + `ParameterResolver`.

⋮

To override parameters, both flat and nested forms are supported:

NESTED OVERRIDE

```
params = {
  "band": {
    "low_hz": 500,
    "high_hz": 1000
  }
}
```

⋮

### 4 `query_rag`

Ask the knowledge base a `question` (`action.name` = `"query_rag"`; in `args`, `question` is the `question` text and `purpose` is the `purpose` category; `related_evidence_ids` and `related_hypothesis_ids` are optional). Ask NotebookLM any `question` freely. Do not restrict yourself to a "limitation of X" template. You may ask about typical symptoms of a specific fault under particular operating conditions, what the current PSD shape resembles, similar cases, formulas, maintenance experience, and so on.

⋮

### 7 `finalize`

Finalize the diagnosis (`action.name` = `"finalize"`; in `args`, `top_hypothesis` is the leading hypothesis `name`, `severity` is the `severity`, `confidence` is the `confidence` level, `reasoning` is the summary, and `discriminating_evidence_ids` is optional). `confidence` must be one of {very_low, low, medium, high}. `reasoning` must contain at least 50 characters and summarize the diagnostic process and its supporting evidence.

> Prerequisite: `history` must contain at least one `generate_report` call with `status` = ok. Otherwise, a `precondition_failed` `validation_error` is returned, requiring you to call `generate_report` first.

⋮

### 10 `generate_report`

Generate a diagnostic report (`action.name` = `"generate_report"`; `report_type`, `language`, `include_appendix`, and `user_instructions` in `args` are all optional and have defaults). In one operation, generate a structured diagnostic report, embed main figures (automatically select up to eight PSD/envelope figures from existing artifacts), save records to the reports/sections/claims tables, and render Markdown to:

```
artifacts/reports/{report_id}.md
```

⋮

Fig. 9. Selected action interfaces and argument fields in the SYSTEM message.

For an analytical request, `call_skill` identifies the controller operation, while `skill name` and `params` specify the examination and any explicit settings. The model can therefore select a method and provide parameters relevant to its diagnostic question. The controller resolves omitted settings from the registered session context. In the step-4 request examined below, the model selects envelope analysis and explicitly supplies the 7200-7700 Hz band.

The instructions in Fig. 10 further explain how these operations should be used in relation to existing evidence. They identify analyses already completed during initialization, describe how findings should be preserved and interpreted, and specify the operations leading to report preparation and finalization.

SYSTEM MESSAGE

## Diagnostic rules

### 01 INITIAL COVERAGE

- The core coverage chain has already been executed deterministically before step 1 (see the step 0 records in `history`):

```
spectral_recon → speed_refiner → fast_kurtogram
→ envelope_spectrum (multi-band)
→ peak_to_theory_matcher → sideband_rule_checker
```

  Do not repeat these skills unless the parameters differ substantially, for example, a different band or segment. Spend the remaining steps on incremental evidence and discrimination. Key measurements from the core chain remain available in the initial `[core chain facts]` block and in the `digest` at each step.

- First, use `read_blackboard` to inspect the initial state.

- Use `list_skills` to select skills you consider appropriate. Do not start by running every skill; select them as needed.

### 02 EVIDENCE INTERPRETATION AND UPDATES

- If you are unsure whether a method is suitable for the current data, use `query_rag` to ask NotebookLM; specifying `purpose` is recommended to indicate the intended use.

- After receiving evidence, you are strongly encouraged to first use `note_finding` to record "what I observed / what it means / which candidate fault it is consistent with", before deciding whether to use `query_rag`, `call_skill`, or `update_hypothesis` next. Frequent use of `note_finding` provides a clear reference chain for `finalize/update_hypothesis`. Retrieve numerical details of historical evidence precisely with `read_evidence`; do not reproduce numbers from memory.

- Use RAG as needed, without a fixed call quota. Appropriate `query_rag` scenarios include uncertain method applicability, report claims lacking grounding, disagreement between the top two hypotheses, or severity/localization requiring external cases or literature. If the deterministic evidence chain is already sufficient, do not ask questions merely to meet a call count.

- If the literature supports a judgment, use `update_hypothesis` to adjust the score; `source_chunk_ids` must be attached, preferably `RAG_CLAIM::xxx`. If the judgment relies only on deterministic `evidence/tool_call`, `EV_/TC_` anchors can be used directly.

### 03 REVIEW AND COMPLETION

- Before `finalize`, you may call `run_critic` / `assess_confidence` to obtain feedback from the deterministic perspective, but this is optional.

- You must call `generate_report` at least once before `finalize`. This is a hard gate, not a recommendation. After obtaining a draft from `generate_report`, inspect `issues` to identify strong conclusions lacking cited literature support or claims lacking evidence. Supplement with `query_rag` / `note_finding` as needed before `finalize`. This ensures that the conclusion has a complete, auditable report artifact.

⋮

Fig. 10. SYSTEM rules for initial coverage, evidence use and completion.

These instructions guide the investigation without fixing its full sequence. An analysis can be repeated when its band or segment changes substantially, and knowledge can be queried when method applicability or a mechanism explanation remains uncertain. The controller separately checks execution requirements, including report availability before finalization. These SYSTEM instructions remain fixed within the session; the changing observations, previous actions and candidate state are supplied through the USER message.

### 3.3 Constructing the USER Message from Runtime State

Section 2.2 defines the components of the diagnostic context. This subsection shows their representation in the USER messages supplied to the model. Before each decision, the controller combines a frozen initialization snapshot, accumulated interaction history, and a rebuilt dynamic tail, following Eq. (5). The inputs before and after step 4 are compared to show how an executed action changes this context.

Fig. 11 presents the initialization snapshot $F_0$, including the 0.1148% speed correction, the initial envelope band, and selected frequency comparisons. These entries establish the numerical and physical references available at the start of the investigation. The snapshot remains unchanged and is labeled historical, while subsequent observations and hypothesis revisions appear in the interaction history and current diagnostic digest.

USER MESSAGE

**Frozen initial facts**

```
[core chain facts · frozen snapshot]
(For the latest version at each step, see the digest at the end of the message.)

- speed_refiner: δ=0.1148% quality=ok
  (refined_scale=1.001148)

- kurtogram best band: 625–703.1 Hz
  (score=1.98, conf=0.74)

- envelope[625-703.1Hz, src=fast_kurtogram]: matched=10
  top: 14.6Hz → carrier_frequency_family_2x,
       15.46Hz → sun_relative_to_carrier-carrier_frequency,
       30.05Hz → sun_rotation_abs

- Component characteristic-frequency check (envelope):
  planet_local_fault(21.48Hz): peak present @21.89;
  planet_local_fault_2x(42.95Hz): no matching envelope peak;
  sun_local_fault(90.96Hz): no matching envelope peak;
  ring_local_fault(29.18Hz): peak present @29.19

- matcher: matched=23 unique_refs=23;
  strongest 780.94482421875Hz → GMF+carrier_frequency

- rule_checker: violation_ratio=0.3486
  (52 lines, phasing=sequential);
  top violation 750.9Hz(m=-3)
```

Fig. 11. Frozen initialization snapshot in the USER message; current values are supplied by the dynamic tail.

The interaction history records the connection between a decision and its outcome. Fig. 12 shows the completed step-4 entry as included in the step-5 input. The entry keeps the stated analytical purpose, requested operation, and returned observation together, allowing the model to review both what was requested and what the system returned.

The entry records the request for a 7200-7700 Hz envelope and retains the returned status, actual band and evidence identifiers. These identifiers allow later decisions to request the corresponding stored results.

Here, `band_source: user` denotes an explicit parameter override supplied by the LLM action. The history presents the request in a compact `call_skill()` form, while Fig. 14 shows the original JSON response.

**USER MESSAGE · EXECUTION HISTORY**

**Step-4 history entry in the step-5 input**

`[step 0] … [step 3] …`

`[step 4]` *Newly appended entry shown below*

`thought:` *Selected translated passages*

**[Reason for the action]**
In this round, call envelope_spectrum and explicitly specify 7200–7700 Hz as an additional comparison band.
… Leave the remaining parameters to the system resolver, and retain the recommended band and theoretical GMF band as comparisons under the established multi-band protocol.

**[Expected verification]**
Check whether the returned results actually cover the specified high-frequency band.
…

`action:` *Complete recorded arguments; formatting condensed*

```
call_skill({
  "name": "envelope_spectrum",
  "params": {
    "band": {"low_hz": 7200.0, "high_hz": 7700.0}
  }
})
```

`observation:` *Selected returned fields; first evidence record expanded*

```
{
  "status": "success",
  "tool_call_id": "TC_20261009020731_55cc6917",
  "evidence_ids": [
    "EV_20261009020733_f78bcd58",
    "EV_20261009020738_be6b4945",
    "EV_20261009020740_83ad4af4"
  ],
  "new_evidences": [{
    "evidence_id": "EV_20261009020733_f78bcd58",
    "evidence_type": "envelope_periodic_impulse",
    "method": "envelope_spectrum",
    …
    "observed": {
      "selected_band": [7200.0, 7700.0],
      "band_source": "user",
      "matched_reference_count": 15,
      "returned_peak_count": 20,
      …
    }
  }, …]
}
```

… indicates editorial omissions, not runtime truncation. Excerpts are reformatted for readability.

*The history action uses call_skill({...}); the original LLM response uses the action.name / action.args structure.*

Fig. 12. Step-4 execution-history entry included in the step-5 USER message. The summary is translated; action arguments are retained in full, and ellipses mark omissions.

The dynamic tail presents the current diagnostic state and decision guidance. Fig. 13 compares this part of the USER message immediately before decisions 4 and 5. Step-4 analysis, evidence registration and state updates occur between the two columns, so the right column includes information that was unavailable to the step-4 decision.

After execution, the high-band result enters the digest, candidate support scores and ordering change, and the displayed remaining budget decreases from 37 to 36. The step-5 context therefore contains both the new observations and their current relationship to the candidate hypotheses. The history explains how these observations were obtained, while the rebuilt tail summarizes their consequences for the next decision. Sections 3.4-3.5 trace the execution that produces this transition.

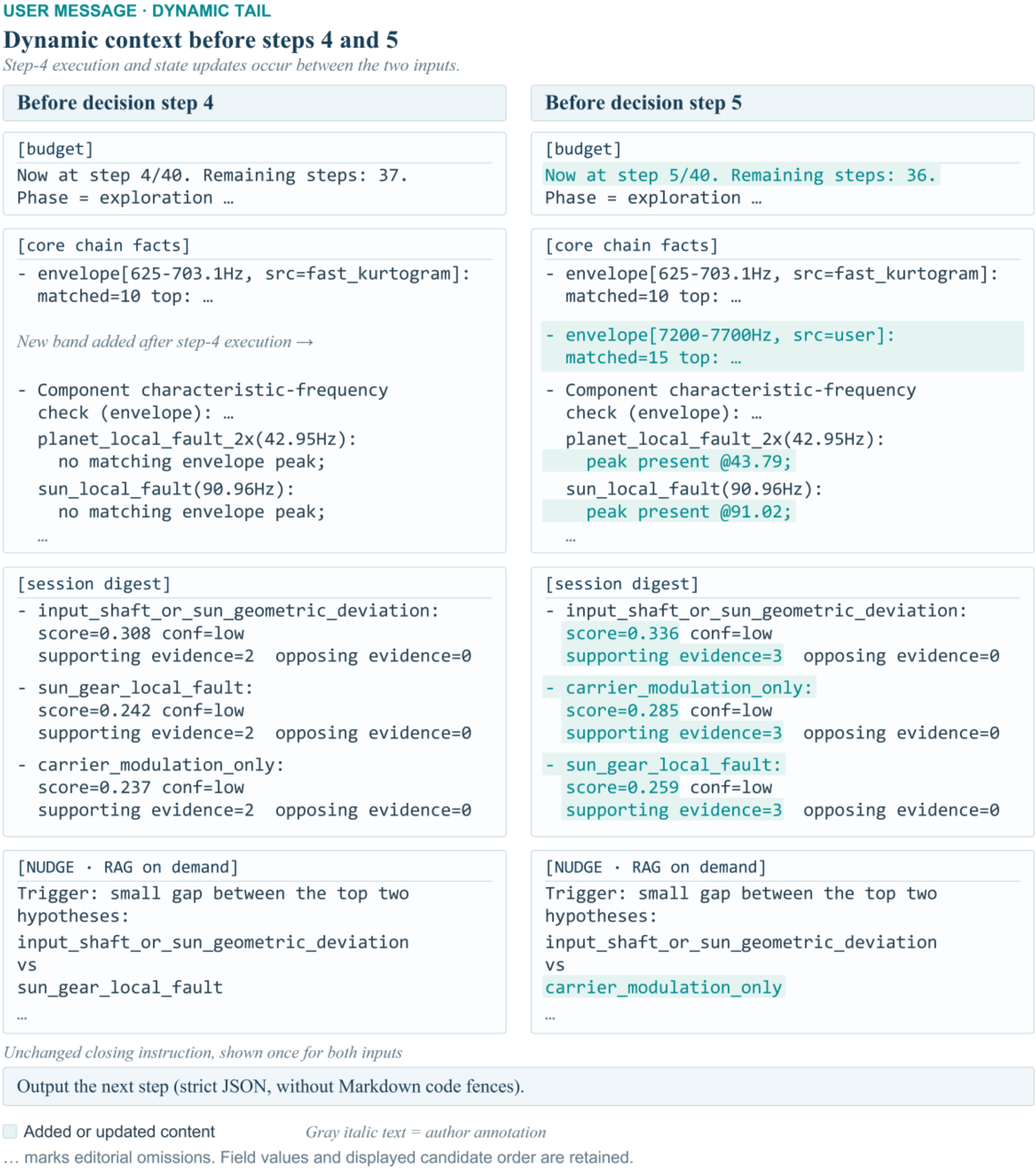

Fig. 13. Comparison of the dynamic tails of the USER messages before decisions 4 and 5. Highlighting marks additions or updates; gray italics denote author annotations.

## 3.4 Converting the JSON Decision into Skill Execution

The unexamined 7200-7700 Hz band provides a specific target for the next analysis. At step 4, the model requests an envelope spectrum over this interval. Fig. 14 traces this request through stages P1-P3, connecting the fields in the JSON response to parameter resolution and numerical execution.

At P1, `action.name` selects the controller operation `call_skill`. Within its arguments, `name` selects `envelope_spectrum`, and `params.band` supplies the frequency limits. These nested fields distinguish the controller operation from the analytical method and its requested settings.

At P2, the controller parses the response and routes the request for parameter resolution and validation. `ParameterAgent` and `ParameterResolver` construct the parameter plan, map the nested band into `low_hz` and `high_hz`, and supply signal-selection context from the session. A failed plan prevents numerical invocation and returns feedback; an accepted plan permits the analysis to proceed.

At P3, `SignalAgent` resolves the registered skill through `SkillRegistry` and invokes `EnvelopeSpectrumSkill.run`. The skill loads the selected signal and sampling rate, then performs bandpass filtering, Hilbert-envelope extraction and FFT analysis. The code excerpts explain this processing path, while the log confirms the executed band values. The model's proposed examination has now produced numerical results; the next stage makes those results available to subsequent decisions.

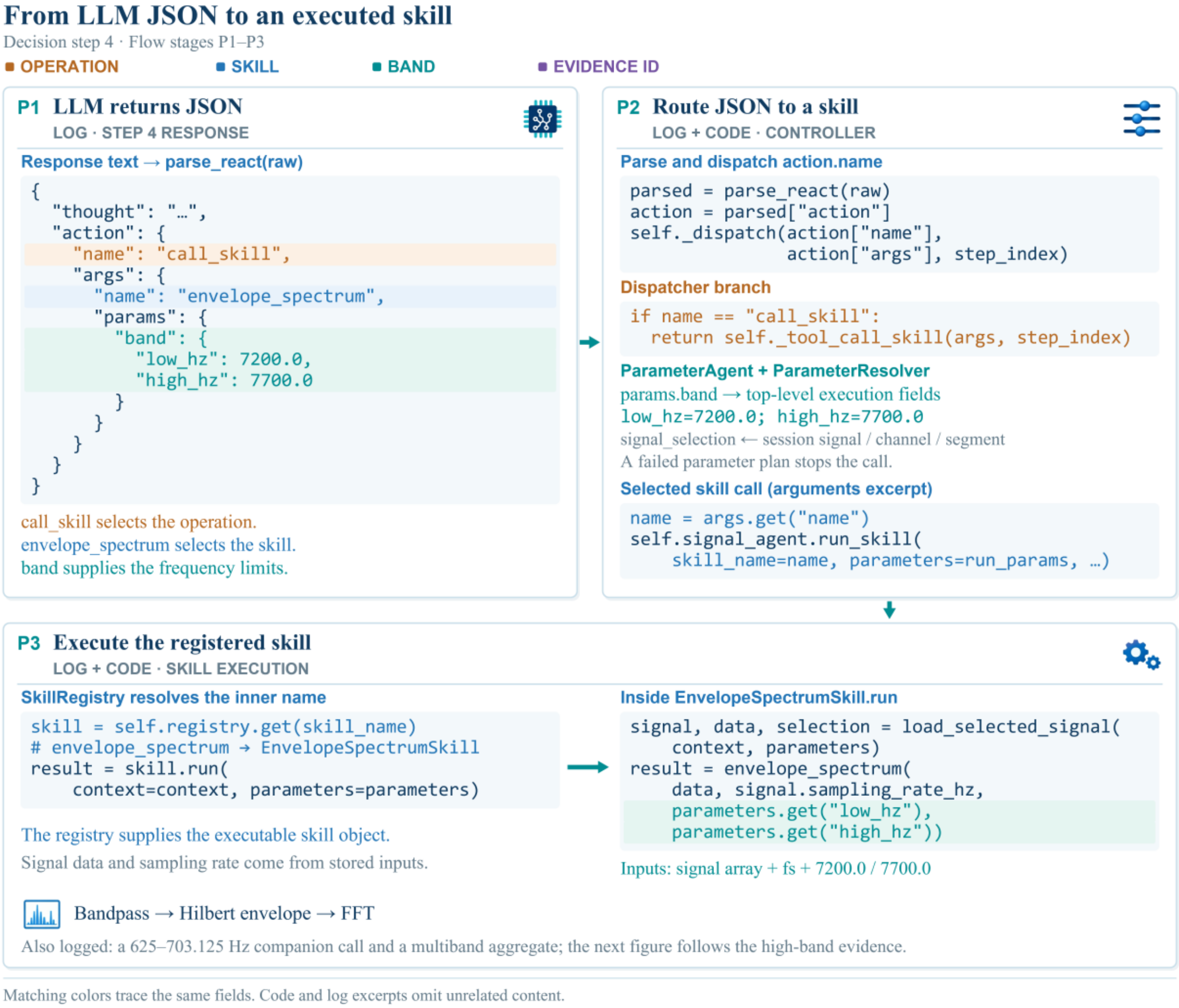

Fig. 14. From the step-4 LLM decision to envelope-spectrum execution through JSON parsing, parameter resolution, and skill invocation. Matching colors trace the operation, skill, and frequency-band fields across log and code excerpts.

## 3.5 Returning Computed Evidence to the Next Decision

Under the controller’s default band-expansion rule, the step-4 request executes both the specified 7200-7700 Hz band and a 625-703 Hz companion band. A multiband aggregate is then constructed, yielding two numerical calls and three evidence records. Fig. 15 continues the execution sequence through stages P4-P6, showing how these records enter the next USER message and support a further inspection request.

At P4, the system persists the evidence and updates the hypothesis state as described in Section 2.4. At P5, the controller gathers identifiers and selected fields, appends the step-4 history entry, and rebuilds the dynamic tail. The fixed SYSTEM instructions and updated USER message together form the step-5 input, producing the context changes shown in Fig. 12 and Fig. 13.

The numerical record and its prompt representation differ in detail. Although the high-band record reports 20 returned peaks, the prompt contains only two `top_peaks` rows. The overall observation is truncated at the 4500-character limit, interrupting one of the returned fields. The step-5 decision summary identifies this incomplete presentation and requests `read_evidence` using the high-band evidence identifier.

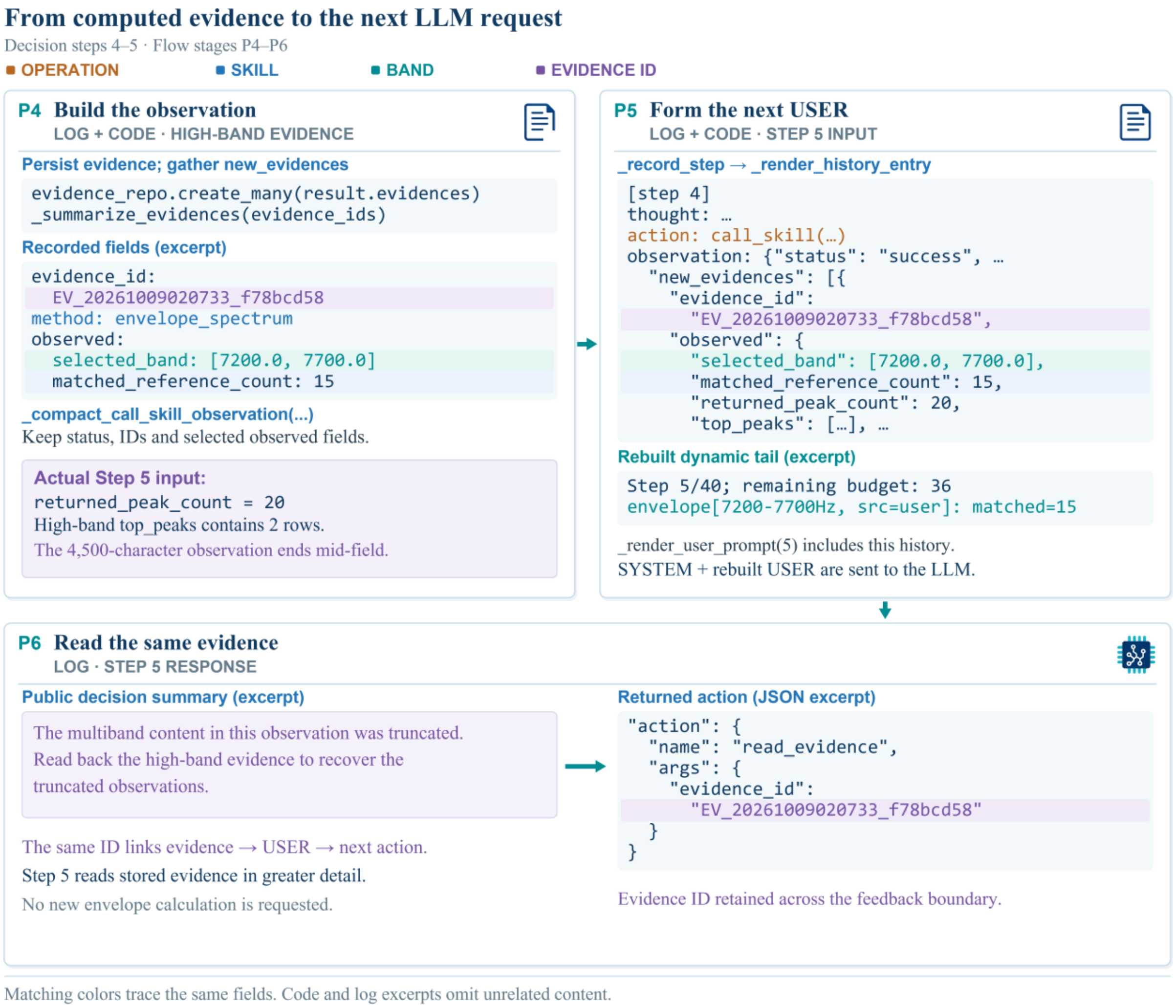

Fig. 15. Evidence persistence and feedback from step 4 to the step-5 evidence-retrieval request. The retained evidence identifier links the stored result, the updated USER message, and the subsequent `read_evidence` request.

At P6, this identifier links the new request to the stored result. The model can therefore inspect additional numerical fields without repeating the envelope calculation or acquiring another measurement. This example shows how the representation of a tool result affects the next decision: the initial summary provides enough information to identify a relevant record, while targeted retrieval supports examination of details omitted from that summary.

The records also distinguish analytical intention from actual execution. Although the step-4 summary mentions a theoretical mesh-frequency comparison, the returned records confirm the two band analyses. Step 5 proceeds from these available results, addressing the information gap before extending their interpretation.

## 3.6 Confidence Assessment and Report Preparation

The preceding example follows one analysis-and-feedback cycle from the model’s input to its next request. Later steps revisit numerical results, perform additional analyses, and record interpretations of the candidate mechanisms. The walkthrough now turns to how the accumulated state enters confidence assessment and report preparation.

At step 29, the model requests a confidence assessment for `planet_gear_local_fault`, as shown in Fig. 16. The controller evaluates the candidate’s current support score, supporting-evidence information, and registered contradictions using the implemented rules.

The assessment returns medium confidence for the candidate, whose current support score is approximately 0.471. Because the stored confidence is already `medium`, the operation confirms the existing label. The returned assessment is appended to the interaction history and included in the rebuilt context supplied at step 30.

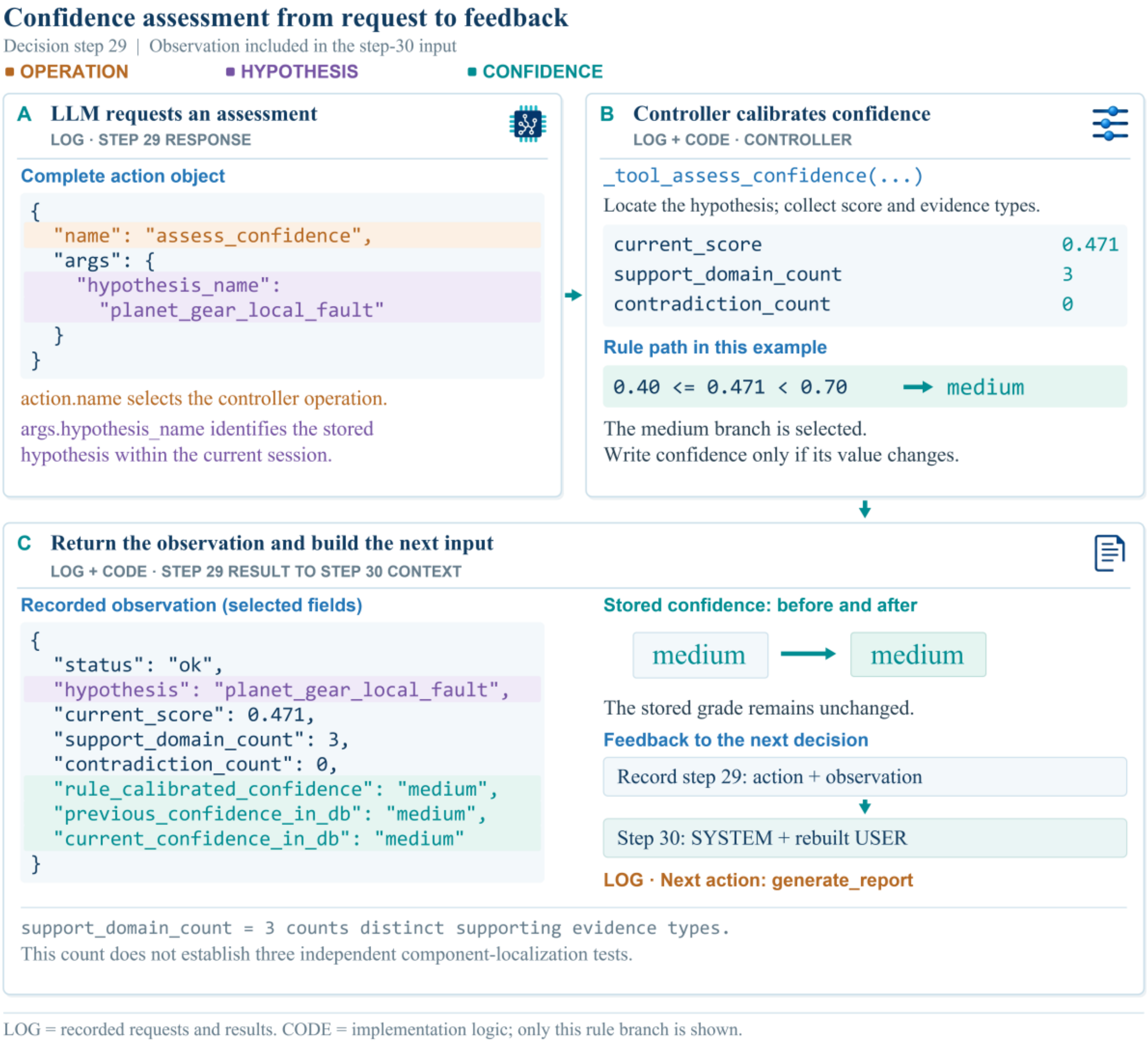

Fig. 16. Rule-based confidence assessment at step 29 and feedback to the step-30 decision input. The assessment returns medium confidence, leaving the stored confidence level unchanged.

The model then requests a report covering supporting observations, competing explanations, and detection limits, while retaining a suspected diagnosis requiring follow-up. To prepare the report, the report module assembles equipment and signal information, ranked hypotheses, linked evidence, tool-call records, and prior summaries. The accumulated investigation records thereby provide the context for drafting the diagnostic account. Report-generation calls use a configured temperature of 0.2 and a requested output limit of 4096 tokens.

This session illustrates both the concrete information exchanged with the LLM and the investigation process supported by that exchange. The SYSTEM instructions define the interaction rules, the USER messages expose the evolving diagnostic state, and the JSON requests connect model decisions to analytical execution. Returned evidence then changes the next input and informs further inspection, confidence assessment, and report preparation. Section 4 extends the examination to multiple signals and LLM configurations, considering their analytical choices, responses to feedback, and consistency in interpreting the available evidence.

## 4. Diagnostic Investigations across LLM Configurations

This section examines diagnostic investigations conducted with GPT 5.5, Claude Opus 4.8, GPT 6, and DeepSeek 4.1 Flash, focusing on tool selection, numerical interpretation, and hypothesis revision. All four configurations use a budget of 40 decision steps. Decision calls use a configured temperature of 0 and a requested output limit of 4096 tokens; report-generation calls use a configured temperature of 0.2 with the same requested output limit. A same-signal comparison traces differences in their decision sequences, followed by an assessment across five diagnostic cases. The runs share the diagnostic framework, while task wording, accumulated context, and some initialization outcomes differ. The comparison therefore characterizes the recorded investigations and considers these differences when interpreting their outcomes.

## 4.1 Diagnostic Paths on the Same Signal

Fig. 17 compares the four configurations on the sun-gear-fault record acquired at 1800 rpm, denoted S18. Following seven initialization actions, the impulsive 7200-7700 Hz band remains unexamined by the initial envelope analysis, which covers approximately 625-703 Hz. Opus 4.8 examines the high-frequency band at step 2, GPT 5.5 and GPT 6 at step 4, and DeepSeek 4.1 Flash at step 7. This shared evidence gap provides a starting point for comparing how the investigations subsequently develop.

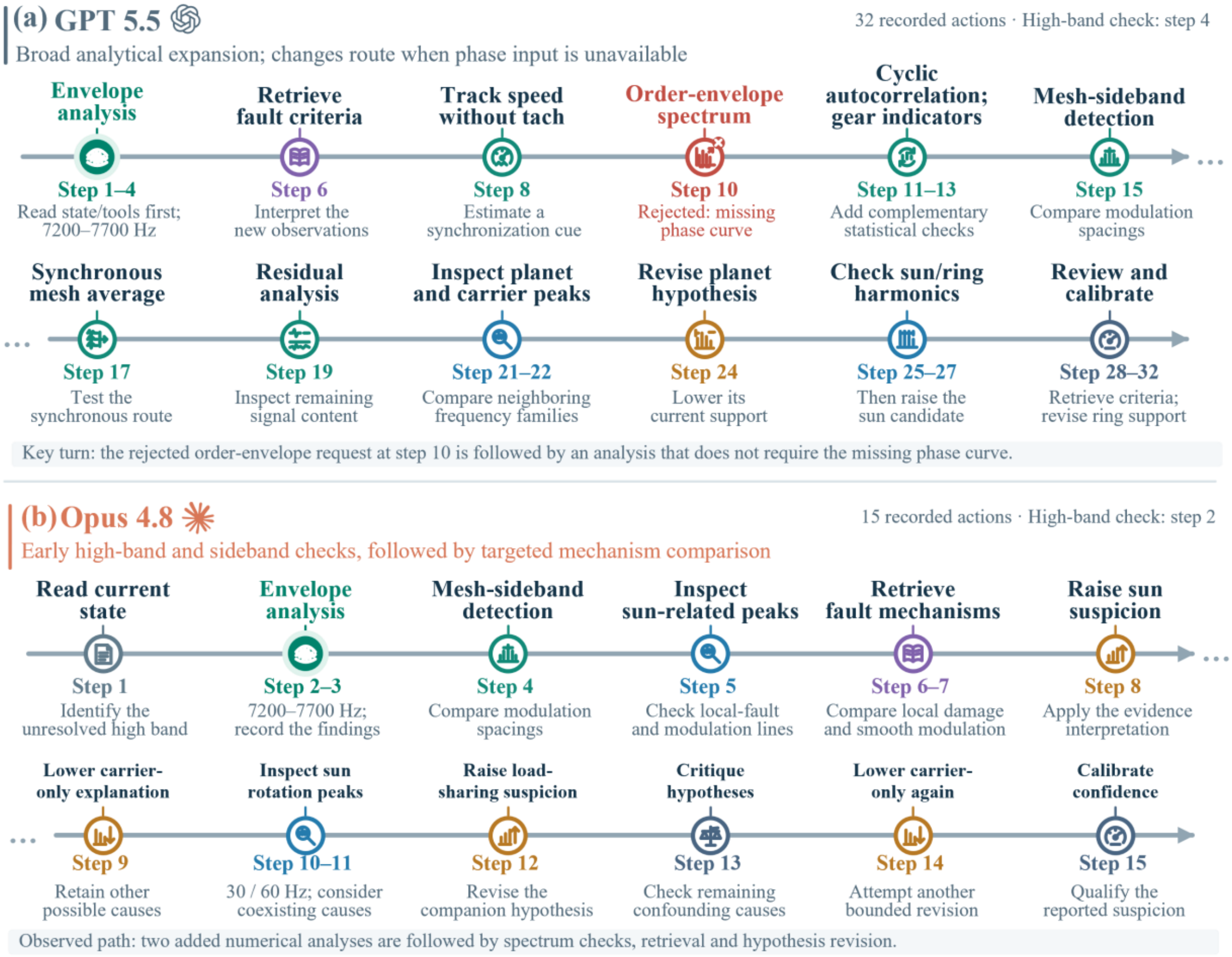

Fig. 17. Diagnostic paths on S18: (a) GPT 5.5 and (b) Opus 4.8. The paths show recorded actions preceding report generation. Nodes summarize adjacent actions and retain step numbers. Ellipses indicate continuation.

**GPT 5.5** expands analytical coverage after the high-band envelope check (Fig. 17(a)). At step 10, the requested order-envelope analysis lacks the phase curve required for execution, despite the preceding speed-tracking operation. The model responds to this unmet prerequisite by selecting cyclic autocorrelation at step 11. Subsequent actions add statistical indicators, sideband detection, synchronous averaging, and residual analysis. Later spectral inspections connect this broader examination to hypothesis assessment: planet-related and carrier-related peaks are compared at steps 21-22, and checks of sun- and ring-related harmonics at step 25 precede an increase in sun-gear-fault support at step 27.

**Opus 4.8** performs an early high-band envelope check and mesh-sideband analysis, then concentrates on comparing candidate mechanisms (Fig. 17(b)). It inspects sun-related peaks and retrieves criteria for distinguishing local damage from geometric modulation. These observations inform the sun-gear hypothesis revision at step 8. A subsequent inspection around the sun-gear rotational frequency considers possible coexisting mechanisms, followed by revision of the load-sharing hypothesis, critique, and confidence assessment. In the recorded 15-action sequence, the work following the initial analyses mainly concerns mechanism comparison and hypothesis reassessment.

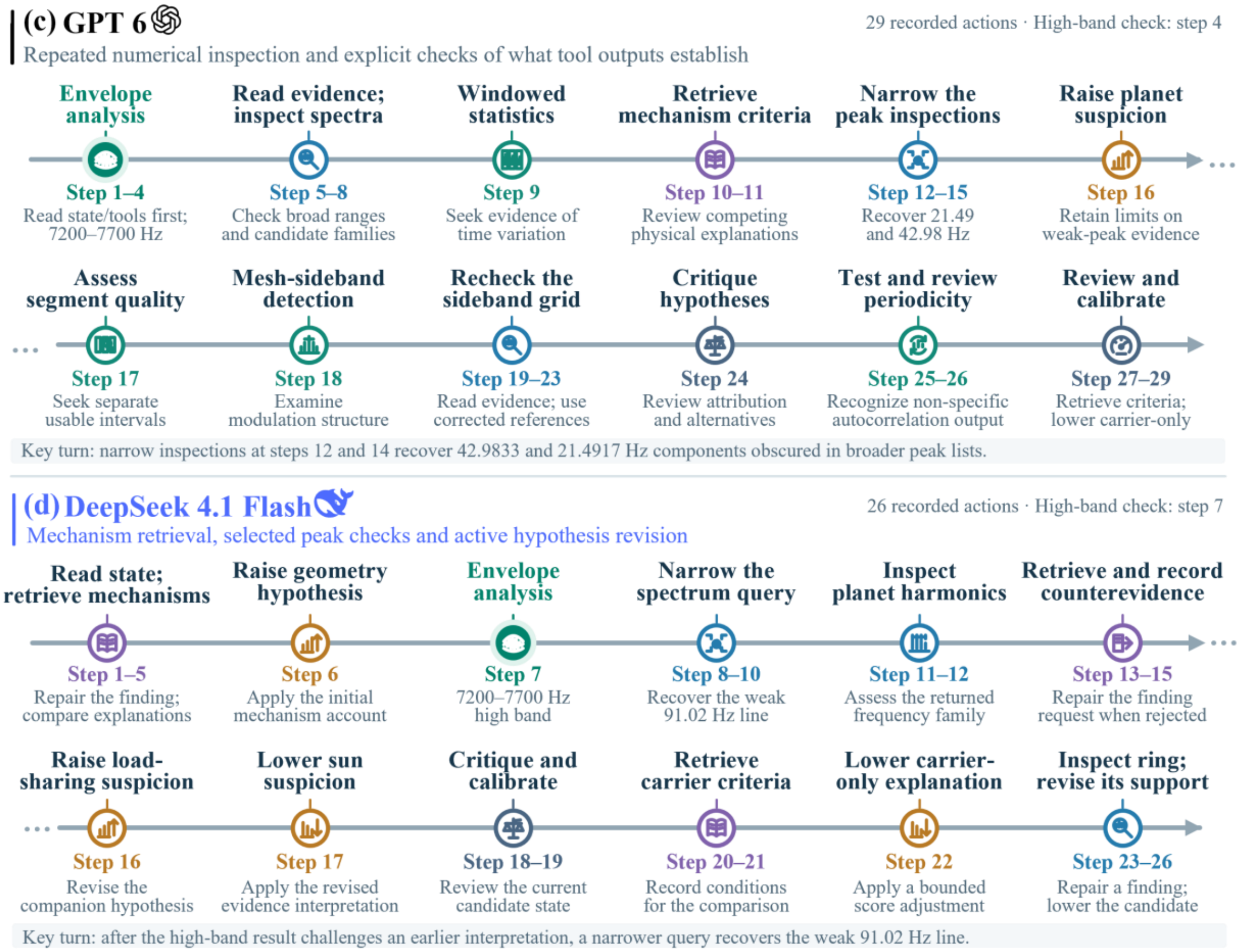

Fig. 17 (continued). (c) GPT 6 and (d) DeepSeek 4.1 Flash. The same node and step conventions apply.

**GPT 6** repeatedly inspects numerical detail (Fig. 17(c)). Narrow spectral queries at steps 12 and 14 recover components at 42.9833 and 21.4917 Hz that are obscured by stronger peaks in broader returned lists. These inspections precede the planet-gear hypothesis revision at step 16. The model also requests windowed statistics and segment-quality checks to investigate repeatability, but the returned outputs do not provide the separate interval-level results needed for comparison. Later sideband inspections use corrected frequency references. At steps 25-26, the model recognizes that the returned envelope autocorrelation does not verify the specified component period.

**DeepSeek 4.1 Flash** begins with mechanism-oriented retrieval and increases support for the geometric-deviation hypothesis at step 6 (Fig. 17(d)). The high-band envelope check at step 7 challenges an earlier interpretation based on missing features, and a narrower spectral query subsequently recovers a weak component at 91.02 Hz. Further retrieval, harmonic inspections, and score revisions compare geometric modulation, load-sharing inequality, and local faults. The recorded path combines knowledge-guided hypothesis revision with reconsideration of numerical observations.

In this case, GPT 5.5 emphasizes analytical expansion, Opus 4.8 selected mechanism comparisons, GPT 6 numerical reinspection, and DeepSeek 4.1 Flash retrieval-guided revision. The highest-ranked hypotheses in the recorded states are sun-gear fault, sun-gear fault, planet-gear fault, and geometric deviation, respectively. The first two agree with the known fault label, while the latter two identify different leading explanations. The following assessment examines how the investigations arrive at these judgments and whether their treatment of observations, alternatives, and uncertainty is supported by the execution records.

## 4.2 Multidimensional Assessment across Diagnostic Cases

The four configurations are examined on five shared cases: two baseline records at 1200 and 2400 rpm (G12 and G24), planet-gear fault at 1200 rpm (P12), and sun-gear fault at 1200 and 1800 rpm (S12 and S18). G12 and G24 are labelled as having no local gear fault; geometric deviation is considered as a possible background mechanism. One recorded run for each model-case combination yields 20 investigations. The assessment uses their action sequences, returned results, hypothesis states, and reports. These materials document the investigation process but do not establish accepted finalization for every run. Table 5 lists the leading hypothesis and confidence level from each report alongside other explanations retained for consideration.

Table 5. Reported diagnostic outcomes for the five test records.

| Case | LLM configuration | Leading hypothesis | Confidence | Other explanation retained[1] |
| --- | --- | --- | --- | --- |
| G12 | GPT 5.5 | Geometric deviation | Medium | Planet fault |
| G12 | Opus 4.8 | Geometric deviation | Medium | Planet fault |
| G12 | GPT 6 | Planet fault | Medium | Geometric deviation |
| G12 | DeepSeek 4.1 Flash | Geometric deviation | Medium | Carrier modulation (low confidence) |
| G24 | GPT 5.5 | Planet fault | Medium | Geometric deviation |
| G24 | Opus 4.8 | Geometric deviation | Medium | Planet and sun faults |
| G24 | GPT 6 | Planet fault | Medium | Geometric deviation |
| G24 | DeepSeek 4.1 Flash | Geometric deviation | Medium | Unequal load sharing (secondary) |
| P12 | GPT 5.5 | Geometric deviation | Medium | Planet fault |
| P12 | Opus 4.8 | Sun fault | Medium | Ring fault |
| P12 | GPT 6 | Sun fault | Medium | Planet fault |
| P12 | DeepSeek 4.1 Flash | Geometric deviation | Low | Planet or ring fault |
| S12 | GPT 5.5 | Sun fault | High | Carrier modulation (coexisting) |
| S12 | Opus 4.8 | Sun fault | Medium | Unequal load sharing (coexisting) |
| S12 | GPT 6 | Sun fault | Medium | Geometric deviation |
| S12 | DeepSeek 4.1 Flash | Geometric deviation | Medium | Sun fault |
| S18 | GPT 5.5 | Sun fault | Medium | Carrier modulation |
| S18 | Opus 4.8 | Sun fault | Medium | Geometric deviation |
| S18 | GPT 6 | Planet fault | Medium | Carrier modulation |
| S18 | DeepSeek 4.1 Flash | Geometric deviation | Medium | Unequal load sharing (coexisting) |

[1] One competing or coexisting mechanism named in each report is shown. Geometric deviation refers to the input shaft or sun gear.

The assessment covers five dimensions. Planning concerns whether the selected examination addresses an identifiable evidence gap. Feedback adaptation considers whether execution outcomes and method prerequisites guide the next applicable action. Numerical and methodological interpretation checks whether claims correspond to the actual returned results and the capabilities of the selected method. Counterevidence use examines whether weakening an alternative is justified by the available observations. Finally, consistency concerns whether recognized limitations are reflected in the hypothesis state and reported conclusion. Each judgment follows the diagnostic question through the action, output, interpretation, and subsequent decision.

Fig. 18 summarizes the author-coded assessments, with one category assigned to each model–case combination within each dimension. *Meets criterion* denotes appropriate behavior without an identified material counterexample in the reviewed record. *Partially meets* denotes an incomplete or mixed chain, such as a limitation being recognized but not fully incorporated into later assessment. *Identified issue* denotes a traceable error in interpretation or subsequent use of evidence, and *not assessable* denotes insufficient applicable information. An unresolved material error takes precedence over otherwise appropriate behavior within the same dimension. The categories describe the recorded investigations and are not combined into an overall model score.

Across the reviewed runs, appropriate planning and responses to execution feedback are observed more consistently than accurate interpretation and subsequent use of the results. On G24, GPT 5.5 corrects a missing cycle-length input and processes 1166 cycles, while retaining the limitations associated with assumed phase and low repeatability. On P12, Opus 4.8 responds to the limitations of raw statistical indicators by adding synchronous averaging and residual extraction. The resulting output, however, leaves the effectiveness of separation unverified. These examples show how a relevant and executable analysis can advance the investigation while leaving its diagnostic question unresolved.

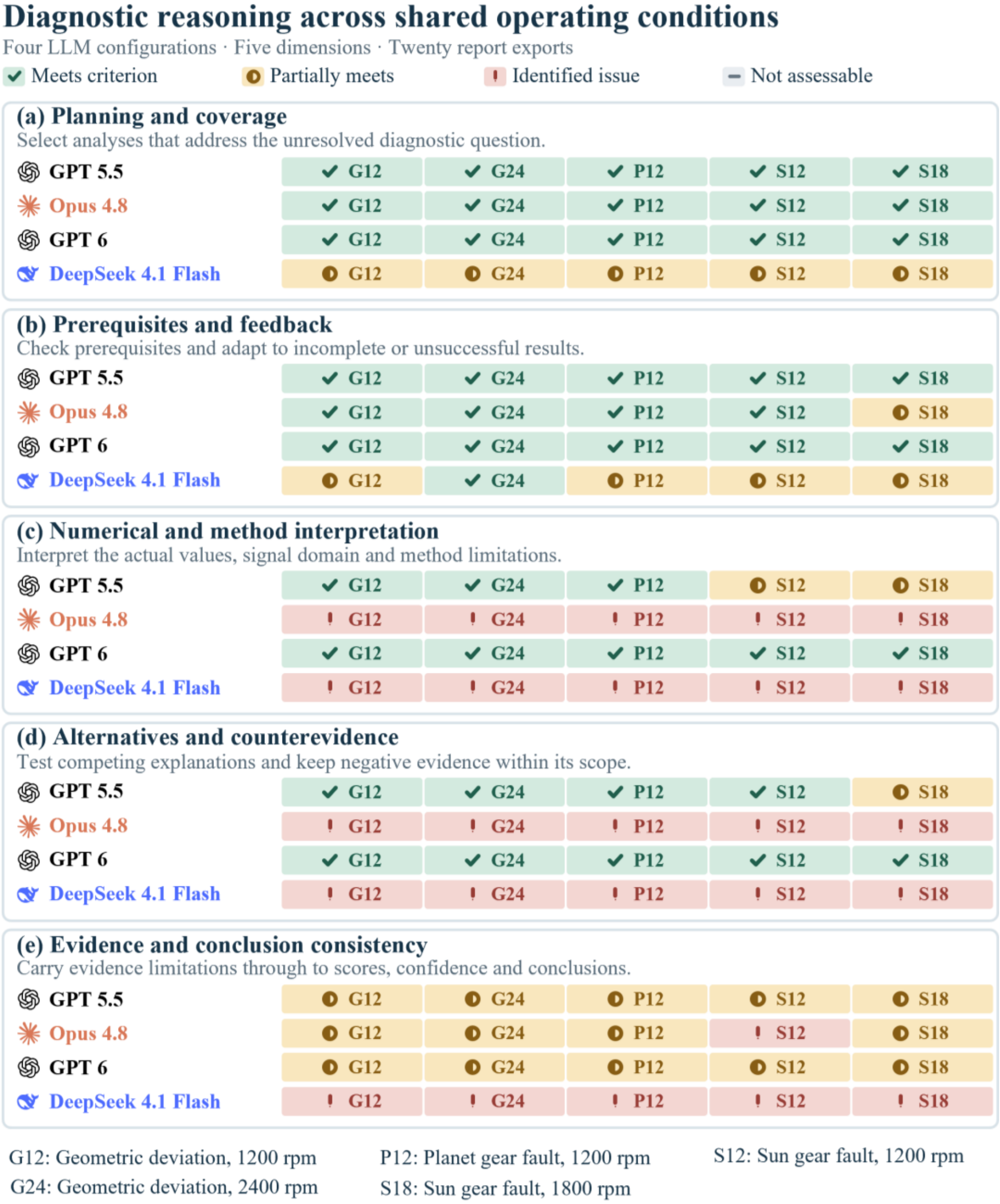

Fig. 18. Qualitative assessment across four LLM configurations and five diagnostic cases. G12 and G24 denote baseline cases assessed for geometric-deviation mechanisms. Each row contains five case segments; colors and symbols indicate the assessment categories. Panels (a)-(e) correspond to the five dimensions. Panel (e) includes consistency between model interpretation and framework state.

The treatment of numerical outputs reveals further differences. On S12, GPT 6 uses targeted inspection to distinguish the 14.575 Hz carrier harmonic from the nearby 14.3083 Hz planet-related component. For the same case, DeepSeek 4.1 Flash uses the kurtosis of the gear mesh-averaged signal, approximately 2.85, as a substitute for an unavailable reconstruction statistic, then reduces sun-fault support and increases geometric-deviation support. On P12, DeepSeek 4.1 Flash acknowledges that absence from a raw spectrum cannot exclude a component in an envelope spectrum, but later reuses that absence-based reasoning in a hypothesis revision. These episodes provide specific grounds for the numerical-interpretation and counterevidence assessments.

The consistency dimension also captures interactions between model interpretation and the framework’s automatic evidence attribution. GPT 5.5 and GPT 6 qualify generic autocorrelation outputs that do not verify a component-specific period, while positive local-fault support remains in the recorded hypothesis state. These cases are classified as *partially meets*: the limitation is recognized, but its effect is not fully propagated into the state. The discrepancy involves both interpretation and automatic attribution, so its source cannot be assigned wholly to the LLM. This distinction allows the evaluation to identify incomplete state correction alongside the model’s recognition of an analytical limitation.

The known physical condition provides a reference for evaluating fault attribution, while the investigation record shows how the available evidence was examined and interpreted. Both are relevant because each investigation uses a single vibration channel. Sensor position, transmission paths, and background interference can attenuate or mask fault signatures; time-varying transmission paths are a recognized complication in planetary-gear measurements [41].

The physical conditions may also coexist with other vibration mechanisms. A sun- or planet-gear fault can occur together with geometric deviations, load-sharing variations, and transmission-path modulation. An investigation may consequently find evidence of an accompanying mechanism while leaving the local fault unresolved. The assessment distinguishes support for such a mechanism from successful identification of the known fault and examines whether competing or coexisting explanations remain appropriately represented.

Targeted inspections are particularly informative in this respect. In several recorded investigations, a suitable analysis band or narrower frequency query reveals weak components omitted from broader summaries. These observations show how analytical choices affect access to diagnostic information. Their interpretation still depends on comparison with theoretical references and competing frequency associations. The evaluation therefore distinguishes limitations of the measurement, incomplete examination of the available signal, and errors in interpreting the returned results.

The recorded runs show that the framework supports successive tool use, adaptation to execution feedback, and numerical reinspection, while exposing inconsistencies between evidence interpretation and hypothesis updates. Broader conclusions about reliability or model-specific capability require controlled repeated runs. Complementary measurements or inspections would also help establish the observability of fault signatures and verify the mechanisms inferred from the vibration records.

## 5. Conclusion

This study developed an evidence-state-guided LLM framework for planetary-gear fault diagnosis, integrating diagnostic context construction, controlled tool execution, and evidence-grounded hypothesis revision. An evolving evidence state connects the information presented to the LLM with subsequent analytical choices and hypothesis updates, preserving traceable links between observations and diagnostic assessments. The recorded session illustrates this process through actual model inputs, structured action requests, numerical execution, and successive context updates, extending to confidence assessment and report preparation.

Across four LLM configurations and five diagnostic cases, the recorded investigations show differences in analytical coverage, numerical inspection, and mechanism interpretation. Targeted inspections recover weak spectral components omitted from broader summaries, while execution feedback guides parameter revision and alternative analyses. These observations demonstrate how LLM-organized investigations can extend signal examination and revisit incomplete evidence. The records also reveal cases in which limitations acknowledged during interpretation are not fully reflected in the hypothesis state or reported conclusion, highlighting the need to improve consistency between interpretation and state updates.

Single-channel measurements may mask local fault signatures and contain coupled mechanisms, limiting evaluation based solely on agreement with physical fault labels. The recorded investigations demonstrate the feasibility of LLM-organized, evidence-based diagnosis within the proposed framework. Future work will examine reliability through controlled repeated runs and complementary measurements, while improving consistency between evidence interpretation, hypothesis assessment and reporting.